\documentclass[letterpaper]{article} 
\usepackage{aaai2027}  
\usepackage[hyphens]{url}  
\usepackage{graphicx} 
\usepackage{natbib}  
\usepackage{caption} 
\usepackage{subcaption}
\usepackage{algorithm}
\usepackage{algorithmic}

\usepackage{newfloat}
\usepackage{listings}
\DeclareCaptionStyle{ruled}{labelfont=normalfont,labelsep=colon,strut=off} 
\floatstyle{ruled}
\newfloat{listing}{tb}{lst}{}
\floatname{listing}{Listing}

\usepackage{booktabs}
\usepackage{amsmath}
\usepackage{amssymb}
\usepackage{multirow}
\usepackage{array}
\usepackage{colortbl}
\definecolor{levelshade}{gray}{0.92}

\title{MapVLM: Hierarchical Map Understanding from Spatial Perception to Route-Level Reasoning}
\author{
    Guikai Xi,
    Deng Wang\corresponding,
    Yue Liu
}
\affiliations{
    Amap, Alibaba Group\\
    \{guikai.xgk, wangdeng.wang, yue.liu\}@alibaba-inc.com
}

\begin{document}

\maketitle


\begin{abstract}
Maps are a distinct visual modality, conveying geographic information through symbols, labels, road networks, and spatial layout rather than natural appearance.
Although general vision-language models (VLMs) excel on natural images, they still perform poorly on map images.
Existing studies mainly evaluate this limitation using heterogeneous task formulations, while adaptation efforts remain task-specific.
This leaves neither a widely adopted definition of the capabilities a unified map-understanding model should acquire nor a common basis for training and evaluation.
To address this gap, we propose a three-level capability hierarchy comprising spatial perception, relational understanding, and route-level reasoning.
Building on this hierarchy, we construct \textbf{MapCogBench}, a large-scale benchmark over map images from a navigation map service that supports unified training and evaluation across 11 tasks, with about 600K training and 9K test samples.
We then train \textbf{MapVLM} based on Qwen3-VL-8B using multi-task supervised fine-tuning followed by reinforcement learning.
Despite its 8B size, it surpasses four proprietary models across all 11 tasks, especially on route-level reasoning, where accuracy rises from near zero in the base model to over 0.7.
Cross-level analyses reveal positive transfer from lower-level to higher-level tasks, showing that the hierarchy is more than a ranking by task complexity.
Although the hierarchy may appear to motivate a phased lower-to-higher schedule, joint training across all levels yields better performance on two backbones, indicating that a capability hierarchy need not be mirrored in the training schedule.
\end{abstract}


\section{Introduction}

\begin{figure*}[t]
\centering
\includegraphics[width=0.66\textwidth]{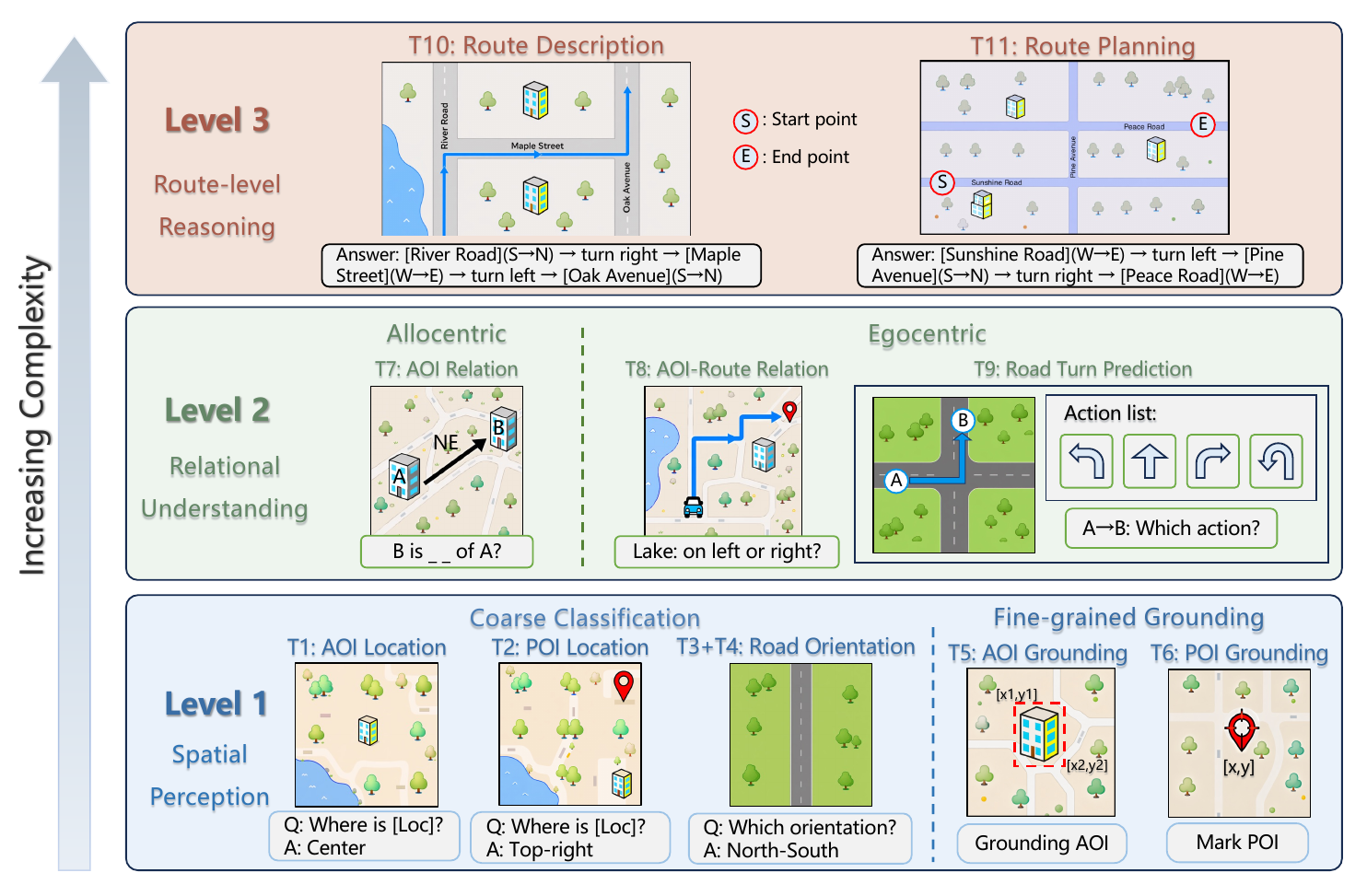}
\caption{Overview of the capability hierarchy for map understanding. The hierarchy comprises three levels of increasing complexity: spatial perception, relational understanding, and route-level reasoning, instantiated as 11 tasks.}
\label{fig:framework}
\end{figure*}

Maps are frequently encountered as visual content in web interfaces, screenshots, and documents. When a system receives a map image together with a natural-language request, it may not have access to the underlying vector map, a geographic database, or a task-specific query interface. This setting therefore calls for vision-language models (VLMs) that can interpret map images directly, without relying on structured geographic data.

Although general VLMs~\cite{bai2025qwen3vl,wang2025internvl35,gemmateam2025gemma3technicalreport} have made rapid progress on natural images, documents, and charts, their ability to interpret map images remains limited. 
Unlike natural images, maps used in everyday applications convey information through cartographic symbols, text labels, road networks, and spatial layout~\cite{maceachren1995maps}. 
Reading such a map goes beyond OCR and object recognition: a model must link labels and symbols to the entities they denote, infer spatial relations from the layout, and reason over routes on the depicted road network.
Because these demands rarely arise for natural images or documents, strong performance on general multimodal inputs does not necessarily translate into map understanding.

Recent map-oriented VLM research has focused primarily on evaluating existing models across heterogeneous map tasks~\cite{chang2022mapqa,mukhopadhyay2025mapwise,srivastava2025mapiq,bhat2026mapverse,dihan2025mapeval,ung2025cartomapqa,bianco2026mapref,xing2025mapbench}, whereas adaptation remains scarce and task-specific~\cite{panagopoulou2025maptrace}. Taken together, prior work provides neither a shared definition of the map-understanding capabilities a single VLM should acquire nor a common basis for unified training and evaluation.

To address this gap, we propose a three-level capability hierarchy that defines what a single VLM should learn. 
As illustrated in Figure~\ref{fig:framework}, it comprises three levels: spatial perception, relational understanding, and route-level reasoning.

Building on this hierarchy, we construct \textbf{MapCogBench}, a large-scale benchmark over map images from a navigation map service. It operationalizes the three levels as 11 tasks, with about 600K training and 9K test samples generated by a rule-verified automated pipeline. Unlike prior map benchmarks, which focus primarily on evaluation, MapCogBench supports unified training as well as evaluation across all 11 tasks. Using it, we train \textbf{MapVLM}, based on Qwen3-VL-8B~\cite{bai2025qwen3vl}, through supervised fine-tuning (SFT) followed by reinforcement learning (RL), with low-rank adaptation (LoRA)~\cite{hu2022lora} employed in both stages.

Experiments show that MapVLM, an 8B model, surpasses four proprietary models (e.g., Gemini 3.1 Pro) across all 11 tasks, raising route-level accuracy from near zero in the base model to over 0.7. Further analysis reveals positive transfer from lower-level to higher-level tasks, providing empirical support for the proposed hierarchy. 
In addition, joint training (mixing tasks from all levels throughout) outperforms a phased lower-to-higher schedule across two backbones, indicating that while the hierarchy organizes map-understanding capabilities, it does not dictate the training schedule.

Our contributions are summarized as follows:
\begin{itemize}
    \item We propose a capability hierarchy for map understanding, defining three capability levels (spatial perception, relational understanding, and route-level reasoning) and instantiating them as 11 concrete tasks.
    \item We construct MapCogBench, a large-scale benchmark over map images from a navigation map service that supports unified training and evaluation across 11 tasks, with about 600K training and 9K test samples.
    \item Using MapCogBench, we train MapVLM based on Qwen3-VL-8B with SFT followed by RL. It surpasses four proprietary models across all 11 tasks, especially on route-level reasoning.
    \item We demonstrate positive transfer from lower-level to higher-level tasks and find that joint training outperforms a phased lower-to-higher-level curriculum on both backbones.
\end{itemize}

\section{Related Work}

\subsection{Map Understanding with VLMs}

Recent work has begun to evaluate VLMs on map images, most commonly by framing map understanding as visual question answering (VQA). Early benchmarks focus on thematic and statistical maps used for data visualization and analysis, such as choropleth maps~\cite{chang2022mapqa,mukhopadhyay2025mapwise,srivastava2025mapiq}. Later efforts broaden the range of map types~\cite{bhat2026mapverse} and move toward real map-service views~\cite{dihan2025mapeval,ung2025cartomapqa}. Others target more specialized settings, such as map grounding through referring-expression comprehension~\cite{bianco2026mapref} and path finding over illustrated, human-readable maps~\cite{xing2025mapbench}. Together, these benchmarks establish valuable evaluation settings and reveal that current VLMs still struggle with map images, particularly on questions requiring spatial reasoning.

Adaptation of VLMs for map understanding, by contrast, remains scarce and largely task-specific. For example, MapTrace~\cite{panagopoulou2025maptrace} fine-tunes a VLM for fine-grained route tracing. Overall, the field has not yet converged on a shared definition of the capabilities a single model should acquire for broad map understanding, nor on a common basis for training and evaluating them.

\subsection{Spatial Reasoning and Capability Organization}
Beyond maps, spatial reasoning poses a broad challenge for VLMs. SpatialVLM~\cite{chen2024spatialvlm} enhances qualitative and quantitative 3D spatial reasoning over real-world images through large-scale spatial VQA training, while VSI-Bench~\cite{yang2025thinking} evaluates whether multimodal language models can perceive, remember, and recall spatial layouts from video. 
Other methods incorporate geometric or depth cues and train on spatial tasks~\cite{cheng2024spatialrgpt,wu2025spatialmllm,zhou2026roborefer}. More directly related to capability organization, SpatialLadder~\cite{spatialladder} stages spatial learning as a perception-to-reasoning progression, whereas HiSpatial~\cite{liang2026hispatial} defines a four-level task hierarchy trained with unified supervised fine-tuning. In the geospatial domain, some work equips VLMs to reason over remote-sensing imagery~\cite{kuckreja2024geochat,zhang2024earthgpt,muhtar2024lhrs,zhang2026geor1}. Although these works operate on natural images, video sequences, or even satellite imagery, they still leave open how to organize the distinct spatial capabilities required for symbolic map images.

Prior work has also organized map tasks. MapRef~\cite{bianco2026mapref} structures a single grounding benchmark along three dimensions (spatial granularity, cartographic representation, and reasoning operation), and CartoMapQA~\cite{ung2025cartomapqa} arranges cartographic map understanding into a task hierarchy spanning feature recognition, measurement, and navigation, positing that higher-level reasoning requires lower-level understanding. Both, however, only evaluate existing models and do not validate their proposed organization through training. We instead organize map understanding into three capability levels (spatial perception, relational understanding, and route-level reasoning), operationalize them as 11 independently verifiable tasks for both unified training and evaluation, and demonstrate cross-level transfer through controlled training experiments: adding lower-level tasks improves higher-level performance.

\subsection{Multi-Task Learning and Training Schedules}
Our study relates to multi-task and curriculum learning. Multi-task learning examines how sharing representations across tasks can yield positive or negative transfer~\cite{zhang2021survey}, whereas curriculum learning orders samples or tasks, often from easier to harder~\cite{bengio2009curriculum,wang2021survey}. When capabilities are organized hierarchically, a lower-to-higher-level curriculum is a plausible choice. SpatialLadder~\cite{spatialladder} adopts this approach and reports that progressive training outperforms joint training in its 3D spatial reasoning setting.

We examine whether this ordering should also govern the training schedule for map understanding. 
In our map setting, however, joint training outperforms a phased lower-to-higher-level curriculum on both backbones, indicating that a capability hierarchy need not be mirrored in the training schedule.

\section{Methodology}
We fine-tune Qwen3-VL-8B into MapVLM using multi-task SFT followed by route-level GRPO. The method comprises three components: a capability hierarchy that organizes map understanding into three levels and is instantiated as 11 tasks (Section~\ref{sec:hierarchy}), a fully automated pipeline for constructing MapCogBench (Section~\ref{sec:data}), and a two-stage training scheme consisting of multi-task SFT followed by RL (Section~\ref{sec:training}).

\subsection{Capability Hierarchy and Task Design}
\label{sec:hierarchy}
We propose a capability hierarchy that gives an operational definition of map understanding for navigation map images. We first define the spatial entities on which the hierarchy operates. Each map image can contain three types of entities: areas of interest (AOIs, e.g., buildings and parks), points of interest (POIs, e.g., shops and stations), and roads, represented by segments and junctions. 
The hierarchy organizes operations over these entities into three levels of increasing complexity: spatial perception, relational understanding, and route-level reasoning. 
These levels progress from identifying and locating individual entities, through inferring their spatial relations, to reasoning over routes in a connected road network.
Each level is further divided into two sublevels of increasing difficulty: coarse versus fine-grained perception, allocentric versus egocentric relations, and route description versus planning. 
Together, the three levels cover a broad range of questions about a map image. Finally, we instantiate the hierarchy as 11 independently verifiable tasks spanning the three levels, as shown in Figure~\ref{fig:framework} and detailed in Table~\ref{tab:tasks}.

\paragraph{Level 1: Spatial Perception (T1--T6).}
Tasks at this level require a model to recognize and locate individual map entities. They span coarse spatial classification and fine-grained visual grounding. AOI Location and POI Location (T1 and T2) predict which cell in a virtual $3 \times 3$ grid over the image contains the target entity. Road Orientation (T3) classifies the orientation of a named road into one of four axes: north--south, east--west, northeast--southwest, or northwest--southeast. Point-Guided Road Orientation (T4) performs the same classification when the target road is indicated by a marked point rather than by its name. AOI Grounding (T5) and POI Grounding (T6) localize an entity by predicting a bounding box and a point, respectively, in image coordinates. 

\paragraph{Level 2: Relational Understanding (T7--T9).}
Building on entity-level perception, tasks at this level require a model to reason about spatial relations in both allocentric and egocentric reference frames. In our navigation setting, the allocentric frame is environment-centered and aligned with the map's north-up coordinate system, whereas the egocentric frame is centered on a traveler and oriented by the direction of travel. Because map images already present an allocentric layout, egocentric tasks require the model to infer the traveler's heading and reorient the reference frame. Only then can it determine which side of the route an entity lies on or which turn action is required. This additional reference frame transformation makes egocentric reasoning more complex than allocentric reasoning in this setting.
  
AOI Relation (T7) evaluates allocentric reasoning by determining the compass direction of one AOI relative to another. AOI--Route Relation (T8) evaluates egocentric reasoning by determining whether an AOI lies to the left or right of a traveler following a directed route. Road Turn (T9) further requires the model to predict the turn action needed to travel from a point on one road to a point on another road connected to it, among four actions: turn left, turn right, go straight, and make a U-turn. 
The three tasks thus progress from allocentric to egocentric reasoning.

\paragraph{Level 3: Route-Level Reasoning (T10--T11).}
Building on spatial perception and relational understanding, tasks at this level require a model to reason over an entire route rather than individual entities or pairwise relations, and to express it as an ordered sequence of road names, travel directions, and turn actions. Route Description (T10) interprets a route already shown on the map image, whereas Route Planning (T11), given only start and end points marked on the image, requires the model to infer a valid route between them over the visible road network, respecting road connectivity and permitted travel directions. Each T11 sample has a single clearly optimal route, so the target route is unambiguous. The two tasks thus progress from interpreting a given route to planning one under endpoint and road-network constraints.

\begin{table*}[t]
\centering
{\small
\begin{tabular*}{\textwidth}{@{\extracolsep{\fill}}cllllccrr@{}}
\toprule
\textbf{Level} & \textbf{Sublevel} & \textbf{ID} & \textbf{Task} & \textbf{Output} & \textbf{Metric} & \textbf{CoT} & \textbf{Train} & \textbf{Test} \\
\midrule
\multirow{6}{*}{L1}
& \multirow{4}{*}{Coarse} & T1 & AOI Location & Grid cell (9) & Accuracy & & 81,000 & 1,800 \\
& & T2 & POI Location & Grid cell (9) & Accuracy & & 81,000 & 1,080 \\
& & T3 & Road Orientation & Orientation (4) & Accuracy & & 80,000 & 800 \\
& & T4 & Point-Guided Road Orientation & Orientation (4) & Accuracy & & 58,000 & 800 \\
\cmidrule{2-9}
& \multirow{2}{*}{Fine} & T5 & AOI Grounding & Bounding box & IoU & & 80,000 & 500 \\
& & T6 & POI Grounding & Point & Recall@10 & & 80,000 & 500 \\
\midrule
\multirow{3}{*}{L2}
& Allocentric & T7 & AOI Relation & Direction (8) & Accuracy & & 52,800 & 1,600 \\
\cmidrule{2-9}
& \multirow{2}{*}{Egocentric} & T8 & AOI--Route Relation & Left / right & Accuracy & \checkmark & 28,000 & 380 \\
& & T9 & Road Turn & Turn action (4) & Accuracy & \checkmark & 30,400 & 600 \\
\midrule
\multirow{2}{*}{L3}
& Description & T10 & Route Description & Route sequence & Accuracy & \checkmark & 14,352 & 518 \\
& Planning & T11 & Route Planning & Route sequence & Accuracy & \checkmark & 11,961 & 493 \\
\midrule
\multicolumn{7}{r}{\textbf{Total}} & \textbf{597,513} & \textbf{9,071} \\
\bottomrule
\end{tabular*}}
\caption{MapCogBench spans three capability levels: spatial perception (L1), relational understanding (L2), and route-level reasoning (L3), instantiated as 11 tasks. The CoT column marks tasks trained to generate a chain of thought before the final answer. For classification tasks, parenthetical values in the Output column indicate the number of classes.}
\label{tab:tasks}
\end{table*}

\subsection{Data Construction}
\label{sec:data}

\begin{figure*}[t]
\centering
\includegraphics[width=\textwidth]{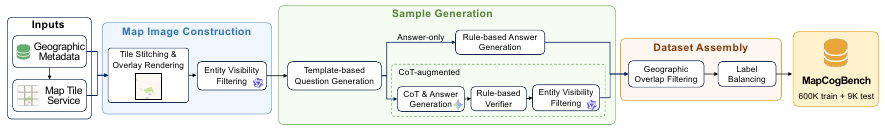}
\caption{Overview of the MapCogBench construction pipeline: from map tiles and geographic metadata, through map image construction, sample generation (answer-only and CoT-augmented, with rule-based verification), and dataset assembly, to about 600K training and 9K test samples.}
\label{fig:dataset}
\end{figure*}

As illustrated in Figure~\ref{fig:dataset}, the pipeline constructs map images, generates answer-only or CoT-augmented question-answer samples, and assembles the final training and test sets. The collected metadata supports deterministic reference answer generation and task-specific rule-based verification, enabling automated construction and verification without manual annotation.

\paragraph{Map image construction.}
Each input image is stitched from map tiles provided by Amap's public tile service, using a $3 \times 3$ grid for L1 and L2 tasks and a $5 \times 5$ grid for L3 tasks to cover larger route extents.
Zoom levels range from 14 to 18, with per-task settings listed in Table~\ref{tab:tile_settings}. The map labels are in Chinese. For tasks referencing specific points or routes (T4 and T8--T11), we add overlays such as marked points, driving routes with directional arrows, and origin and destination markers. Most tasks use a single input image. Route Description (T10) instead provides two images, one clean and one with the route overlaid, so the route does not occlude the road labels needed to describe it. As an early filtering step, Qwen3-VL-235B-A22B-Instruct checks whether all required map elements are visible. A sample is discarded as invalid if the target specified in the question is not visible or, for an L3 task, if any road name in the reference route is not visible in the image.

\paragraph{Sample generation.}
We apply task-specific rules to sample valid entities and routes from the metadata and instantiate them as questions, using one of five templates per sample for L1 and L2 tasks and a single template for L3 tasks. The questions and answers are in English, with entity names kept in their original Chinese. For every sample, we derive a deterministic rule-based reference answer from the metadata: for L1 and L2 tasks a direct mapping (e.g., from a pixel position to a grid cell), and for L3 tasks a route from a sampled trajectory, written as a sequence of road names, travel directions, and turn actions.
\textit{Answer-only samples} (T1--T7) use this reference directly.
For T8--T11, which involve reference frame transformation or sequential route reasoning, we additionally construct \textit{CoT-augmented samples} by generating rationales with Gemini 3.1 Pro in a think-answer format and then applying reference-guided self-reflection.
A sample is retained only if it passes an independent task-specific rule-based verification against the same reference, and a second entity visibility filter then discards any sample whose chain of thought names a place not visible in the image. 

\paragraph{Dataset assembly.}
To prevent train-test leakage, we remove training images whose geographic coverage overlaps any test image. For classification tasks, we apply label-balanced sampling to avoid class imbalance. Perception data are abundant, so we cap each L1 task at about 80K to limit imbalance across levels. Within each split, samples from all 11 tasks are merged and globally shuffled, yielding about 600K training and 9K test samples. We provide question templates and construction details in Appendix~\ref{app:dataset_construction} and representative examples in Appendix~\ref{sec:examples}.

\subsection{Training}
\label{sec:training}

Training has two stages: multi-task SFT followed by Group Relative Policy Optimization (GRPO)~\cite{shao2024deepseekmath} on route-level tasks.

\paragraph{Multi-task SFT.}
We fine-tune Qwen3-VL-8B jointly on all 11 tasks using a single shared LoRA adapter. By default, samples from all tasks are shuffled together without a phased curriculum.

\paragraph{GRPO for route-level reasoning.}
Route-level reasoning tasks require chaining many atomic decisions, making the final answer highly sensitive to local errors: a full route is correct only if every road name, travel direction, and turn action is correct. Consequently, SFT yields substantially lower accuracy here than at other levels. Therefore, after SFT, we apply GRPO to the route-level (L3) tasks, using its token-level loss normalization variant~\cite{yu2026dapo}. The reward is rule-based, first checking format compliance and then content correctness:

\begin{equation}
r(y) =
\begin{cases}
1, & \text{if } \operatorname{fmt}(y) \wedge \operatorname{correct}(y), \\
0.1, & \text{if } \operatorname{fmt}(y) \wedge \neg\operatorname{correct}(y), \\
0, & \text{if } \neg\operatorname{fmt}(y).
\end{cases}
\end{equation}
Here, $\operatorname{fmt}(y)$ is true when $y$ follows the required \texttt{<think>...</think><answer>...</answer>} format. A well-formatted but incorrect output receives a partial reward of 0.1 to encourage correct formatting. The predicate $\operatorname{correct}(y)$ is evaluated using the same rule-based route evaluator used at test time. It is true only if the predicted road names, travel directions, and turn actions all match the ground-truth route in traversal order.

\section{Experiments}

\subsection{Experimental Setup}
\label{sec:setup}

\paragraph{Model and training.}
We freeze the Qwen3-VL-8B backbone and apply LoRA with rank $r=32$ and scaling factor $\alpha=64$ to all attention and MLP projection layers of the language model. We first perform multi-task SFT for one epoch, training the single shared adapter on all 11 tasks with AdamW and a cosine learning-rate schedule from a peak of $1\times10^{-4}$ to a minimum of $10\%$ of the peak. We use a per-device batch size of 4 and gradient accumulation over 2 steps, with a maximum sequence length of 8192 tokens. 
After training, we merge the SFT adapter into the backbone and use the merged model to generate 8 responses for each training sample in T10 and T11. Samples with all correct or all incorrect responses are discarded. We train a new adapter ($r=32$, $\alpha=64$) on the retained samples for one GRPO epoch with a cosine schedule peaking at $1\times10^{-5}$ and no KL penalty ($\beta=0$).
During GRPO training, we sample 8 candidate completions per prompt, each with a maximum length of 2000 tokens. Unless otherwise noted, the transfer and schedule analyses below use SFT without GRPO to isolate the effects of task composition and training schedule. All training experiments are run on $16\times$ NVIDIA H100 GPUs.

\paragraph{Baselines.}
We compare our model against four proprietary models (Gemini 3.1 Pro, GPT-5.4, Claude Opus 4.6, and Qwen3.7-Plus) and five open-source instruction-tuned models (Qwen3-VL~\cite{bai2025qwen3vl} at 8B, 32B, and 235B-A22B, and Gemma 3~\cite{gemmateam2025gemma3technicalreport} at 12B and 27B). All baseline models are evaluated zero-shot. On the two coordinate-related grounding tasks (T5, T6), we follow each model's own officially recommended prompting and coordinate convention (e.g., normalized coordinates with reversed axis order for Gemini, and raw pixels for Claude) and map all predictions to image pixels before scoring, so all scores share the same pixel-space metric. All models are evaluated at a temperature of 0.6, and at a top-$p$ of 0.8 where supported.

\paragraph{Metrics.}
We use the per-task metrics listed in Table~\ref{tab:tasks}. For AOI Grounding (T5), we average IoU over all test samples, with zero for missing or unparseable boxes. For POI Grounding (T6), Recall@10 is the fraction of predictions within 10 pixels of the target. For Route Description (T10) and Route Planning (T11), a route is counted correct only if all its road names, travel directions, and turn actions match the reference in order. Because zero-shot baselines are not trained for our route format, we add missing square brackets around road names before applying the same evaluator.

\subsection{Main Results}

\begin{table*}[t]
\centering
{\small
\begin{tabular*}{\textwidth}{@{\extracolsep{\fill}}lcccccccccccc@{}}
\toprule
& \multicolumn{6}{c}{\textbf{Level 1}} & \multicolumn{3}{c}{\textbf{Level 2}} & \multicolumn{2}{c}{\textbf{Level 3}} & \\
\cmidrule(lr){2-7} \cmidrule(lr){8-10} \cmidrule(lr){11-12}
\multirow{2}{*}{\textbf{Model}} & \textbf{T1} & \textbf{T2} & \textbf{T3} & \textbf{T4} & \textbf{T5} & \textbf{T6} & \textbf{T7} & \textbf{T8} & \textbf{T9} & \textbf{T10} & \textbf{T11} & \multirow{2}{*}{\textbf{Avg}} \\
 & Acc. & Acc. & Acc. & Acc. & IoU & R@10 & Acc. & Acc. & Acc. & Acc. & Acc. & \\
\midrule
\multicolumn{13}{l}{\textit{Proprietary models}} \\
Gemini 3.1 Pro & 0.940 & \underline{0.901} & 0.854 & 0.821 & 0.573 & 0.250 & \underline{0.794} & \underline{0.932} & \underline{0.912} & \underline{0.583} & \underline{0.558} & \underline{0.738} \\
GPT-5.4 & 0.909 & 0.858 & \underline{0.868} & \underline{0.873} & 0.493 & 0.184 & 0.673 & 0.682 & 0.430 & 0.156 & 0.114 & 0.567 \\
Claude Opus 4.6 & 0.859 & 0.807 & 0.494 & 0.505 & 0.259 & 0.112 & 0.593 & 0.842 & 0.455 & 0.351 & 0.357 & 0.512 \\
Qwen3.7-Plus & \underline{0.942} & 0.897 & 0.767 & 0.745 & 0.722 & \underline{0.660} & 0.687 & 0.813 & 0.758 & 0.481 & 0.533 & 0.728 \\
\midrule
\multicolumn{13}{l}{\textit{Open-source models}} \\
Qwen3-VL-8B & 0.828 & 0.785 & 0.477 & 0.527 & 0.720 & 0.158 & 0.538 & 0.476 & 0.280 & 0.000 & 0.000 & 0.436 \\
Qwen3-VL-32B & 0.857 & 0.836 & 0.655 & 0.650 & 0.527 & 0.248 & 0.718 & 0.474 & 0.368 & 0.000 & 0.000 & 0.485 \\
Qwen3-VL-235B-A22B & 0.901 & 0.874 & 0.557 & 0.618 & \underline{0.766} & 0.492 & 0.732 & 0.479 & 0.345 & 0.008 & 0.000 & 0.525 \\
Gemma-3-12B & 0.492 & 0.459 & 0.464 & 0.409 & 0.013 & 0.004 & 0.268 & 0.497 & 0.273 & 0.000 & 0.000 & 0.262 \\
Gemma-3-27B & 0.528 & 0.522 & 0.479 & 0.396 & 0.002 & 0.000 & 0.344 & 0.474 & 0.260 & 0.000 & 0.000 & 0.273 \\
\midrule
\multicolumn{13}{l}{\textit{MapVLM (ours, Qwen3-VL-8B)}} \\
SFT (per-task) & \textbf{0.986} & \textbf{0.954} & \textbf{0.993} & 0.990 & 0.863 & 0.798 & 0.874 & 0.834 & 0.670 & 0.471 & 0.383 & 0.801 \\
SFT (unified) & 0.983 & \textbf{0.954} & 0.990 & 0.989 & 0.869 & \textbf{0.806} & 0.868 & 0.947 & \textbf{0.940} & 0.724 & 0.659 & 0.884 \\
SFT+GRPO (unified) & 0.982 & \textbf{0.954} & 0.990 & \textbf{0.991} & \textbf{0.874} & 0.802 & \textbf{0.876} & \textbf{0.955} & 0.937 & \textbf{0.770} & \textbf{0.720} & \textbf{0.896} \\
\bottomrule
\end{tabular*}}
\caption{Main results on MapCogBench. Task definitions are provided in Table~\ref{tab:tasks}. R@10 denotes Recall@10, the fraction of T6 predictions within 10 pixels of the target, and Avg is the mean over all 11 tasks. Bold indicates the overall best, and underlining indicates the best baseline. The SFT (per-task) row aggregates 11 single-task specialists, each with its own LoRA adapter, whereas the unified rows report one model evaluated on all 11 tasks.}
\label{tab:main_results}
\end{table*}

Table~\ref{tab:main_results} compares all models across the 11 tasks. Among the proprietary baselines, Gemini 3.1 Pro attains the best average, and Qwen3.7-Plus is the strongest on the two grounding tasks (0.722 IoU and 0.660 Recall@10). Among the open-source models, Qwen3-VL outperforms Gemma 3 overall, but both produce essentially no correct route on the route-level tasks. After multi-task SFT, the single 8B MapVLM surpasses every zero-shot baseline on all 11 tasks, averaging 0.884 versus Gemini's 0.738. The unified model also exceeds the single-task specialists (average score of 0.801), an advantage we attribute to cross-level transfer in Section~\ref{sec:transfer}.

Route-level reasoning is the hardest level even for the proprietary models: the strongest, Gemini 3.1 Pro, reaches only 0.583 and 0.558. MapVLM goes well beyond this: SFT alone reaches 0.724 and 0.659 on T10 and T11, respectively, and GRPO further raises them to 0.770 and 0.720 (+0.046 and +0.061), showing that reinforcement learning can further improve these complex, multi-step reasoning tasks. As a result, GRPO lifts the overall average from 0.884 to 0.896, while leaving the other nine tasks nearly unchanged. 
Beyond the default SFT LoRA rank ($r=32$), we evaluate SFT ranks of
16, 64, and 128 while holding the GRPO LoRA rank at 32. GRPO improves
accuracy on both route-level tasks at all four SFT ranks, as reported
in Table~\ref{tab:sft_lora_rank}.

\begin{table}[tb]
\centering
{\setlength{\tabcolsep}{4pt}
\begin{tabular}{lrcc}
\toprule
\textbf{Training data} & \textbf{Samples} & \textbf{T10} & \textbf{T11} \\
\midrule
L3                    & 26K  & 0.546 & 0.572 \\
\midrule
L1 + L3               & 486K & 0.689 & 0.643 \\
L1 (downsampled) + L3 & 177K & 0.681 & 0.627 \\
L2 + L3               & 138K & 0.691 & 0.651 \\
\midrule
L1 + L2 + L3          & 600K & \textbf{0.724} & \textbf{0.659} \\
\bottomrule
\end{tabular}}
\caption{Transfer from lower-level capabilities (L1 and L2) to route-level reasoning (L3) on Qwen3-VL-8B, evaluated on Route Description (T10) and Route Planning (T11).}
\label{tab:transfer}
\end{table}

\begin{table}[tb]
\centering
\begin{tabular}{lccc}
\toprule
\textbf{Training data} & \textbf{T7} & \textbf{T8} & \textbf{T9} \\
\midrule
L2      & 0.854 & 0.882 & 0.897 \\
L1 + L2 & \textbf{0.885} & \textbf{0.939} & \textbf{0.943} \\
\bottomrule
\end{tabular}
\caption{Transfer from spatial perception (L1) to relational understanding (L2) on Qwen3-VL-8B, evaluated on AOI Relation, AOI--Route Relation, and Road Turn (T7--T9).}
\label{tab:transfer_l2}
\end{table}

\begin{table*}[!t]
\centering
{\small
\begin{tabular*}{\textwidth}{@{\extracolsep{\fill}}lcccccccccccc@{}}
\toprule
& \multicolumn{6}{c}{\textbf{Level 1}} & \multicolumn{3}{c}{\textbf{Level 2}} & \multicolumn{2}{c}{\textbf{Level 3}} & \\
\cmidrule(lr){2-7} \cmidrule(lr){8-10} \cmidrule(lr){11-12}
\textbf{Schedule} & \textbf{T1} & \textbf{T2} & \textbf{T3} & \textbf{T4} & \textbf{T5} & \textbf{T6} & \textbf{T7} & \textbf{T8} & \textbf{T9} & \textbf{T10} & \textbf{T11} & \textbf{Avg} \\
\midrule
\multicolumn{13}{l}{\textit{Qwen3-VL-8B}} \\
Shuffle & 0.983 & 0.954 & 0.990 & 0.989 & 0.869 & 0.806 & 0.868 & 0.947 & 0.940 & 0.724 & 0.659 & 0.884 \\
Curriculum & 0.969 & 0.941 & 0.978 & 0.969 & 0.848 & 0.792 & 0.823 & 0.768 & 0.622 & 0.380 & 0.495 & 0.780 \\
~+ phase warmup & 0.969 & 0.942 & 0.970 & 0.971 & 0.848 & 0.776 & 0.821 & 0.768 & 0.568 & 0.400 & 0.477 & 0.774 \\
Anti-curriculum & 0.984 & 0.956 & 0.991 & 0.988 & 0.873 & 0.804 & 0.639 & 0.621 & 0.582 & 0.048 & 0.000 & 0.681 \\
\midrule
\multicolumn{13}{l}{\textit{Gemma-3-12B}} \\
Shuffle & 0.982 & 0.953 & 0.984 & 0.984 & 0.848 & 0.636 & 0.874 & 0.961 & 0.948 & 0.510 & 0.566 & 0.840 \\
Curriculum & 0.964 & 0.933 & 0.974 & 0.974 & 0.525 & 0.096 & 0.797 & 0.687 & 0.712 & 0.162 & 0.268 & 0.645 \\
~+ phase warmup & 0.961 & 0.941 & 0.973 & 0.953 & 0.577 & 0.100 & 0.813 & 0.484 & 0.687 & 0.120 & 0.262 & 0.624 \\
Anti-curriculum & 0.977 & 0.946 & 0.988 & 0.984 & 0.867 & 0.692 & 0.530 & 0.513 & 0.392 & 0.000 & 0.000 & 0.626 \\
\bottomrule
\end{tabular*}}
\caption{Shuffle versus curriculum across all 11 tasks on two backbones. All runs use the same training data and total steps.}
\label{tab:curriculum}
\end{table*}

\subsection{Cross-Level Transfer}
\label{sec:transfer}

Beyond ordering tasks by complexity, the hierarchy encodes a cross-level dependency in which higher-level tasks build on lower-level capabilities. This dependency has two empirical implications: co-training gains should concentrate on higher-level tasks, and adding lower-level tasks should improve higher-level performance. We examine each implication on Qwen3-VL-8B. First, we contrast the unified model with single-task specialists to determine which tasks benefit from co-training. Second, we compare models trained on different combinations of levels to assess each lower level's contribution to higher-level performance.

\paragraph{Unified SFT versus single-task SFT.}
\mbox{Table~\ref{tab:main_results}} compares the unified model with single-task specialists trained separately for each task under otherwise identical settings. Differences are small for perception (T1--T6) and allocentric relational understanding (T7), all within $\pm0.008$. In contrast, unified training yields substantial gains on egocentric relational understanding and route-level reasoning, with improvements of 0.113 on T8, 0.270 on T9, 0.253 on T10, and 0.276 on T11.

\paragraph{Lower levels improve higher-level performance.}
Table~\ref{tab:transfer} reports the effect of adding each lower level to route-level training. Training only on the two route-level reasoning tasks yields 0.546 and 0.572 on T10 and T11, respectively. Adding either lower level substantially improves both accuracies. Perception raises the T10 and T11 accuracies to 0.689 and 0.643, relational understanding raises them to 0.691 and 0.651, and training on all three levels is best, reaching 0.724 and 0.659. Because L1 contains substantially more training data than L2, we repeat the L1 + L3 experiment with L1 downsampled to a scale comparable to L2. The reduced L1 still raises T10 and T11 to about the level of L2 + L3 (Table~\ref{tab:transfer}), indicating that L1's contribution to route-level reasoning is not solely an artifact of its larger sample count. Upward transfer also occurs from spatial perception to relational understanding. As shown in Table~\ref{tab:transfer_l2}, jointly training the three relational-understanding tasks with the perception tasks raises accuracy on T7, T8, and T9 by 0.031, 0.058, and 0.047, respectively. Together, these results reveal positive transfer from lower-level tasks to both higher levels: relational understanding and route-level reasoning. This upward transfer pattern also holds on Gemma-3-12B (see Table~\ref{tab:transfer_both_gemma}).

\subsection{Training Schedule: Shuffle versus Curriculum}
\label{sec:schedule}

Given the validated hierarchy, a natural hypothesis is that a lower-to-higher-level curriculum (training the levels in sequence) should outperform uniform shuffling (joint training on all levels in a single stage). We thus compare uniform shuffling with a three-phase lower-to-higher-level curriculum and include two diagnostic variants: restarting the learning-rate warmup at each phase boundary and reversing the phase order (anti-curriculum).

As Table~\ref{tab:curriculum} shows, on Qwen3-VL-8B, uniform shuffling outperforms the lower-to-higher curriculum, with large gaps on the upper levels (+0.179 on T8, +0.318 on T9, +0.344 on T10, and +0.164 on T11).
Restarting the learning-rate warmup at each phase boundary does not improve over the plain curriculum on nearly all tasks, indicating that low learning rates in later phases do not explain the gap. The anti-curriculum performs worse overall and exhibits a different failure pattern. Although it trains the route-level tasks first, their accuracies are near zero (0.048 on T10 and 0.000 on T11), while its relational-understanding accuracies are also substantially below those under uniform shuffling. We analyze this failure in detail in Appendix~\ref{app:schedule}.

The same pattern holds on a second backbone, Gemma-3-12B, where uniform shuffling outperforms the curriculum on the upper levels. The diagnostic variants behave similarly: phase warmup does not improve overall performance, and the anti-curriculum yields zero on both route-level tasks. Unlike the Qwen3-VL-8B curriculum, the Gemma-3-12B curriculum also leaves fine-grained grounding (T5 and T6) far below shuffle, while coarse perception (T1--T4) remains stable on both backbones.

\begin{table}[t]
\centering
{\setlength{\tabcolsep}{6pt}
\begin{tabular}{lcc}
\toprule
\textbf{Replay fraction} & \textbf{T10} & \textbf{T11} \\
\midrule
Curriculum & 0.380 & 0.495 \\
\midrule
0.2 & 0.600 & 0.588 \\
0.4 & 0.645 & 0.615 \\
0.6 & 0.672 & 0.653 \\
0.8 & 0.716 & 0.651 \\
\midrule
Uniform shuffle & 0.724 & 0.659 \\
\bottomrule
\end{tabular}}
\caption{Effect of replaying lower-level data during the final L3 phase on Qwen3-VL-8B. The replay fraction is the proportion of L1 and L2 data added.}
\label{tab:replay}
\end{table}

The curriculum trains the route-level tasks last, so their deficit cannot result from overwriting by a later phase. This also means the final phase lacks the lower-level data that shuffling mixes in throughout. To test whether this lack explains the deficit, we replay the missing lower-level data into the final phase on Qwen3-VL-8B, and route-level accuracy generally rises from the curriculum baseline toward the shuffle result as the replay fraction increases from 0.2 to 0.8, as shown in Table~\ref{tab:replay}. Because replay also adds training samples and optimization steps, the recovery cannot be attributed solely to restored cross-level exposure. It is nevertheless consistent with the curriculum deficit arising in part from this missing exposure.

\section{Conclusion}
We proposed a three-level capability hierarchy for map understanding and built MapCogBench to support unified training and evaluation. We then trained MapVLM, based on Qwen3-VL-8B, with SFT and GRPO. Despite its 8B size, MapVLM surpasses the four proprietary models on all 11 tasks, especially on route-level reasoning tasks. Cross-level analysis on both backbones shows positive transfer from lower to higher levels, so the hierarchy is more than an ordering by complexity. Yet joint training outperforms a strictly phased lower-to-higher schedule on both backbones, showing that a capability hierarchy need not be mirrored in the training schedule. By unifying the three levels in a single model, MapVLM provides a foundation for map-aware assistants that operate directly on map images when structured geographic data or map APIs are unavailable.

By design, MapCogBench draws on a single map style with Chinese labels and keeps only clean, rule-verifiable cases. Its road-turn and route tasks are restricted to samples with simple road structures and turn actions from a fixed set of four (turn left, turn right, go straight, and make a U-turn). By keeping labels unambiguous, this design supports reliable evaluation and analysis, but it leaves out complex road structures (e.g., interchanges), which demand a richer set of actions and harder route reasoning. Extending the framework to these structures, a wider range of map styles and languages, and more reasoning tasks (e.g., inferring user intent from map trajectories) is a natural step toward general map understanding.

\bibliography{aaai2027}


\twocolumn[{%
  \centering
  {\LARGE\bfseries Appendix\par}
  \medskip
}]
\appendix
\setcounter{table}{0}
\renewcommand{\thefigure}{A\arabic{figure}}
\setcounter{figure}{0}
\renewcommand{\thetable}{A\arabic{table}}
\section{Dataset Construction}
\label{app:dataset_construction}
\paragraph{Sample filtering.}
We apply lightweight, task-specific filters to remove samples with an ambiguous reference answer. Because each sample's tile layout and in-image coordinates can be computed from its metadata, these filters run before any image is rendered. For AOI Location and POI Location (T1, T2), we retain samples whose targets can be assigned a single label in the nine-region grid. For the Road Orientation tasks (T3, T4), we discard cases whose computed direction falls near a boundary between two direction classes. For the Road Turn and route tasks (T9--T11), we keep only samples whose turn actions are limited to turn left, turn right, go straight, and U-turn. Route Planning (T11) additionally requires the reference route to be the unique shortest path over the visible directed road network, so that exact-match scoring is well defined. A reference route is considered unique if no feasible alternative exists or if the second-shortest route is at least 15\% longer and the length difference exceeds 10 meters. Table~\ref{tab:route_complexity} summarizes route complexity for T10 and T11 on the test split.

\paragraph{Map image construction.}
Table~\ref{tab:tile_settings} shows the settings used to construct the map images for each task. Each input image is stitched from adjacent map tiles with Chinese labels, using a $3\times3$ grid for the L1 and L2 tasks and a $5\times5$ grid for the wider-area L3 tasks. Tasks that reference specific points or routes (T4 and T8--T11) add overlays on the base map: red markers for points and route endpoints, and a blue polyline with directional arrows for the route itself. Unlike the other tasks, Route Description (T10) uses two images, one clean and one with the route overlaid, so that the overlay does not occlude the road labels needed to describe the route.

\begin{table*}[!tbp]
\centering
{\setlength{\tabcolsep}{6pt}
\begin{tabular}{cllcccl}
\toprule
\textbf{Level} & \textbf{ID} & \textbf{Task} & \textbf{Zoom} & \textbf{Tiles} & \textbf{Images} & \textbf{Overlay} \\
\midrule
\multirow{6}{*}{L1} & T1 & AOI Location & 17--18 & $3\times3$ & 1 & -- \\
 & T2 & POI Location & 17--18 & $3\times3$ & 1 & -- \\
 & T3 & Road Orientation & 18 & $3\times3$ & 1 & -- \\
 & T4 & Point-Guided Road Orientation & 18 & $3\times3$ & 1 & point A \\
 & T5 & AOI Grounding & 14--17 & $3\times3$ & 1 & -- \\
 & T6 & POI Grounding & 17--18 & $3\times3$ & 1 & -- \\
\midrule
\multirow{3}{*}{L2} & T7 & AOI Relation & 16--18 & $3\times3$ & 1 & -- \\
 & T8 & AOI--Route Relation & 17 & $3\times3$ & 1 & route with arrows \\
 & T9 & Road Turn & 18 & $3\times3$ & 1 & points A, B \\
\midrule
\multirow{2}{*}{L3} & T10 & Route Description & 18 & $5\times5$ & 2 & route with arrows \\
 & T11 & Route Planning & 18 & $5\times5$ & 1 & points S, E \\
\bottomrule
\end{tabular}}
\caption{Per-task map image construction settings. L1, L2, and L3 denote spatial perception, relational understanding, and route-level reasoning. Each map tile is $256\times256$ pixels, so $3\times3$ grids are rendered at $768\times768$ and $5\times5$ grids at $1280\times1280$.}
\label{tab:tile_settings}
\end{table*}

\paragraph{Map coverage.}
The training and test sets contain 542,979 and 8,796 distinct maps, averaging 1.10 and 1.03 samples per map, respectively. Images with the same center tile, zoom level, and tile grid size are counted as one map, even if they have different task-specific overlays. Zoom levels range from 14 to 18, with levels 17 and 18 accounting for 93.6\% of training samples and 93.3\% of test samples. Each split includes maps from 34 province-level regions in China. Together, the training and test maps cover approximately 234,000~km$^2$, with overlapping areas counted only once.

\paragraph{Prompt templates.}
Figures~\ref{fig:l1_prompts}, \ref{fig:l2_prompts}, and~\ref{fig:l3_prompts} show the complete prompt templates for all tasks, including their answer options and output formats. Each question is written in English and instantiated from a task-specific template, using one of five paraphrase templates per sample for the L1 and L2 tasks (T1--T9) and a single template for the L3 tasks (T10 and T11). Placeholders are filled from each sample's metadata, with entity and road names kept in their original Chinese. As required by the prompt, answer-only tasks emit the answer directly, whereas the chain-of-thought (CoT) tasks (T8--T11) use a think-answer format. A complete example case for each task is provided in Section~\ref{sec:examples}.

\begin{figure*}[!tbp]
\centering
{\small
\setlength{\fboxsep}{1.5pt}
\setlength{\fboxrule}{0.5pt}
\noindent\fcolorbox{black!35}{black!3}{%
\begin{minipage}{0.96\textwidth}
\textbf{T1: AOI Location}
\par
\textbf{User prompt templates:}
\par
1. Which part of the image is "\texttt{[PLACE]}" in? Pick the best option from: \texttt{[CHOICES]}. \newline
2. Look at the map and decide which part of the image "\texttt{[PLACE]}" is in. Options: \texttt{[CHOICES]}. \newline
3. Find "\texttt{[PLACE]}" on the map and choose which part it is in from: \texttt{[CHOICES]}. \newline
4. Based on the map, which part of the image is "\texttt{[PLACE]}" in? Please choose from: \texttt{[CHOICES]}. \newline
5. Decide which part of the map "\texttt{[PLACE]}" is in, choosing from: \texttt{[CHOICES]}. \par\medskip
\texttt{[CHOICES]}: [top-left, top-center, top-right, middle-left, center, middle-right, bottom-left, bottom-center, bottom-right] \par\smallskip
Every template above ends with: \texttt{Output format: \{"answer": "the best option"\}}
\end{minipage}}
\par\vspace{0.5pt}
\noindent\fcolorbox{black!35}{black!3}{%
\begin{minipage}{0.96\textwidth}
\textbf{T2: POI Location}
\par
\textbf{User prompt templates:}
\par
1. Which part of the image is "\texttt{[PLACE]}" in? Pick the best option from: \texttt{[CHOICES]}. \newline
2. Look at the map and decide which part of the image contains "\texttt{[PLACE]}". Options: \texttt{[CHOICES]}. \newline
3. Find "\texttt{[PLACE]}" on the map and choose which part contains it from: \texttt{[CHOICES]}. \newline
4. Based on the map, which part of the image contains "\texttt{[PLACE]}"? Please choose from: \texttt{[CHOICES]}. \newline
5. Decide which part of the map "\texttt{[PLACE]}" is in, choosing from: \texttt{[CHOICES]}. \par\medskip
\texttt{[CHOICES]}: [top-left, top-center, top-right, middle-left, center, middle-right, bottom-left, bottom-center, bottom-right] \par\smallskip
Every template above ends with: \texttt{Output format: \{"answer": "the best option"\}}
\end{minipage}}
\par\vspace{0.5pt}
\noindent\fcolorbox{black!35}{black!3}{%
\begin{minipage}{0.96\textwidth}
\textbf{T3: Road Orientation}
\par
\textbf{User prompt templates:}
\par
1. Which way does the road "\texttt{[PLACE]}" run on the map? Pick the best option from: \texttt{[CHOICES]}. \newline
2. Look at the map and decide the orientation of the road "\texttt{[PLACE]}". Options: \texttt{[CHOICES]}. \newline
3. Find the road "\texttt{[PLACE]}" on the map and choose which way it runs from: \texttt{[CHOICES]}. \newline
4. Based on the map, which way does the road "\texttt{[PLACE]}" run? Please choose from: \texttt{[CHOICES]}. \newline
5. Decide the direction the road "\texttt{[PLACE]}" runs, choosing from: \texttt{[CHOICES]}. \par\medskip
\texttt{[CHOICES]}: [east-west, north-south, southeast-northwest, northeast-southwest] \par\smallskip
Every template above ends with: \texttt{Output format: \{"answer": "the best option"\}}
\end{minipage}}
\par\vspace{0.5pt}
\noindent\fcolorbox{black!35}{black!3}{%
\begin{minipage}{0.96\textwidth}
\textbf{T4: Point-Guided Road Orientation}
\par
\textbf{User prompt templates:}
\par
1. The red point A on the map lies on a road. Which way does that road run? Pick the best option from: \texttt{[CHOICES]}. \newline
2. Look at the map and decide the orientation of the road that the red point A lies on. Options: \texttt{[CHOICES]}. \newline
3. Find the red point A on the map and choose which way the road it lies on runs from: \texttt{[CHOICES]}. \newline
4. Based on the map, which way does the road marked by the red point A run? Please choose from: \texttt{[CHOICES]}. \newline
5. Decide the direction the road under the red point A runs, choosing from: \texttt{[CHOICES]}. \par\medskip
\texttt{[CHOICES]}: [east-west, north-south, southeast-northwest, northeast-southwest] \par\smallskip
Every template above ends with: \texttt{Output format: \{"answer": "the best option"\}}
\end{minipage}}
\par\vspace{0.5pt}
\noindent\fcolorbox{black!35}{black!3}{%
\begin{minipage}{0.96\textwidth}
\textbf{T5: AOI Grounding}
\par
\textbf{User prompt templates:}
\par
1. Find the area that "\texttt{[PLACE]}" covers on the map and return the bounding box around it in JSON. \newline
2. Locate "\texttt{[PLACE]}" on the map and output the bounding box of the area it covers. \newline
3. On the map, find the whole area of "\texttt{[PLACE]}" and give its bounding box. \newline
4. Identify the area of "\texttt{[PLACE]}" on the map and return its bounding-box coordinates. \newline
5. Return the bounding box that covers the entire area of "\texttt{[PLACE]}" on the map in JSON. \par\medskip
Every template above ends with: \texttt{Output format: \{"bbox\_2d": [x1,y1,x2,y2], "label": "place name"\}}
\end{minipage}}
\par\vspace{0.5pt}
\noindent\fcolorbox{black!35}{black!3}{%
\begin{minipage}{0.96\textwidth}
\textbf{T6: POI Grounding}
\par
\textbf{User prompt templates:}
\par
1. Find "\texttt{[PLACE]}" on the map and output its location as point coordinates in JSON. \newline
2. Locate "\texttt{[PLACE]}" on the map and return the coordinates of the point marking its location. \newline
3. On the map, find the point where "\texttt{[PLACE]}" is and output its coordinates. \newline
4. Identify the position of "\texttt{[PLACE]}" on the map and give its point coordinates. \newline
5. Mark the point where "\texttt{[PLACE]}" is located on the map and return its coordinates in JSON. \par\medskip
Every template above ends with: \texttt{Output format: \{"point\_2d": [x, y], "label": "place name"\}}
\end{minipage}}}
\caption{Prompt templates for the Level 1 tasks (spatial perception, T1--T6). Each sample draws one of the five paraphrases. \texttt{[CHOICES]} is filled with the listed options, and the output-format suffix on the last line is appended to every template. All six tasks are answer-only.}
\label{fig:l1_prompts}
\end{figure*}

\begin{figure*}[!tbp]
\centering
{\small
\setlength{\fboxsep}{4pt}
\setlength{\fboxrule}{0.5pt}
\noindent\fcolorbox{black!35}{black!3}{%
\begin{minipage}{0.96\textwidth}
\textbf{T7: AOI Relation}
\par\smallskip
\textbf{User prompt templates:}
\par\smallskip
1. Which direction is "\texttt{[PLACE\_A]}" from "\texttt{[PLACE\_B]}" on the map? Pick the best option from: \texttt{[CHOICES]}. \newline
2. Look at the map and decide which direction "\texttt{[PLACE\_A]}" is from "\texttt{[PLACE\_B]}". Options: \texttt{[CHOICES]}. \newline
3. Relative to "\texttt{[PLACE\_B]}", which direction is "\texttt{[PLACE\_A]}"? Choose from: \texttt{[CHOICES]}. \newline
4. Based on the map, where is "\texttt{[PLACE\_A]}" relative to "\texttt{[PLACE\_B]}"? Please choose from: \texttt{[CHOICES]}. \newline
5. Decide which direction "\texttt{[PLACE\_A]}" is from "\texttt{[PLACE\_B]}", choosing from: \texttt{[CHOICES]}. \par\medskip
\texttt{[CHOICES]}: [north, south, east, west, northeast, northwest, southeast, southwest] \par\smallskip
Every template above ends with: \texttt{Output format: \{"answer": "the best option"\}}
\end{minipage}}

\medskip

\noindent\fcolorbox{black!35}{black!3}{%
\begin{minipage}{0.96\textwidth}
\textbf{T8: AOI--Route Relation}
\par\smallskip
\textbf{User prompt templates:}
\par\smallskip
1. The blue line on the map is the driving route, and the arrows on it show the travel direction. From the driver's perspective, is "\texttt{[PLACE]}" on the left or right side of the route? Think carefully before answering. \newline
2. The blue line shows the driving route and the arrows show the travel direction. From the driver's perspective, is "\texttt{[PLACE]}" on the left or right side of the route? Think carefully before answering. \newline
3. Based on the blue route and the travel direction shown by the arrows, from the driver's perspective, is "\texttt{[PLACE]}" on the left or right of the route? Think carefully before answering. \newline
4. Look at the driving route (the blue line) and its direction arrows. From the driver's perspective, is "\texttt{[PLACE]}" on the left or right of the route? Think carefully before answering. \newline
5. The blue line and arrows show the driving route and its travel direction. From the driver's perspective, is "\texttt{[PLACE]}" on the left or right side of the route? Think carefully before answering. \par\medskip
Every template above ends with: \newline
{\ttfamily Output format:\newline
<think>\newline
\strut\newline
</think>\newline
<answer>\newline
\{"answer": "left or right"\}\newline
</answer>}
\end{minipage}}

\medskip

\noindent\fcolorbox{black!35}{black!3}{%
\begin{minipage}{0.96\textwidth}
\textbf{T9: Road Turn}
\par\smallskip
\textbf{User prompt templates:}
\par\smallskip
1. You are driving from the road at point A to the road at point B. Which driving action should you take? Pick the best option from: \texttt{[CHOICES]}. Think carefully before answering. \newline
2. Which driving action is needed to go from point A to point B? Choose from: \texttt{[CHOICES]}. Think carefully before answering. \newline
3. Look at points A and B on the map. Which action should the vehicle take to go from A to B? Options: \texttt{[CHOICES]}. Think carefully before answering. \newline
4. To drive from point A to point B, which action should you take? Choose from: \texttt{[CHOICES]}. Think carefully before answering. \newline
5. Decide the correct driving action for going from point A to point B. The options are: \texttt{[CHOICES]}. Think carefully before answering. \par\medskip
\texttt{[CHOICES]}: [turn left, turn right, go straight, U-turn] \par\smallskip
Every template above ends with: \newline
{\ttfamily Output format:\newline
<think>\newline
\strut\newline
</think>\newline
<answer>\newline
\{"answer": "the best option"\}\newline
</answer>}
\end{minipage}}}
\caption{Prompt templates for the Level 2 tasks (relational understanding, T7--T9). Each sample draws one of the five paraphrases. \texttt{[CHOICES]} is filled with the listed options, and the suffix at the bottom of each box is appended to every template. T7 is answer-only, whereas T8 and T9 are CoT tasks that use a think-answer format.}
\label{fig:l2_prompts}
\end{figure*}

\begin{figure*}[!tbp]
\centering
{\small
\setlength{\fboxsep}{4pt}
\setlength{\fboxrule}{0.5pt}
\noindent\fcolorbox{black!35}{black!3}{%
\begin{minipage}{0.96\textwidth}
\textbf{T10: Route Description}
\par\smallskip
\textbf{User prompt:}
\par\smallskip
Figure 1 and Figure 2 show the same area on a map of China (right-hand traffic). The blue line in Figure 2 is the user's driving route. You are a professional map expert. Please describe the user's current driving route based on the provided images. Note: do not include any POIs passed along the route in the answer, such as shops, restaurants, stores, hotels, etc. Answer in English, but keep road names in their original text as shown on the map.
\par\medskip
\# Output Format Requirements
\par
{\ttfamily <think>\newline \strut\newline </think>\newline <answer>\newline [road name (if the road name is not shown or is incomplete in the image, output "unnamed road")](road direction, e.g., N to S / SE to NW, etc.)->action (one of: turn left / turn right / go straight / U-turn)->[road name](road direction)->action->[road name](road direction)\newline </answer>}
\end{minipage}}

\medskip

\noindent\fcolorbox{black!35}{black!3}{%
\begin{minipage}{0.96\textwidth}
\textbf{T11: Route Planning}
\par\smallskip
\textbf{User prompt:}
\par\smallskip
This is a map of an area in China (right-hand traffic). The starting point S and the destination E are marked with red dots on the map. You are a professional map expert. Based on the road connectivity and travel direction, plan a reasonable driving route from S to E, and describe it in driving order using ``road name + road direction + turning action''.
\par\medskip
\# Requirements
\par
- Only describe the roads actually taken from S to E, output in driving order. \newline
- Road names must be text visible on the map; for roads whose name is not visible, or is unclear/incomplete, uniformly output ``unnamed road''. \newline
- Do not output passing POIs (buildings such as shops, restaurants, stores, hotels, etc.) in the answer. \newline
- Answer in English, but keep road names in their original text as shown on the map.
\par\medskip
\# Output Format Requirements
\par
{\ttfamily <think>\newline \strut\newline </think>\newline <answer>\newline [road name (if the road name is not shown on the map, or is unclear/incomplete, output "unnamed road")](road direction, e.g., N to S / SE to NW, etc.)->action (one of: turn left / turn right / go straight / U-turn)->[road name](road direction)->action->[road name](road direction)\newline </answer>}
\end{minipage}}

\medskip

\noindent\fcolorbox{black!35}{black!3}{%
\begin{minipage}{0.96\textwidth}
\textbf{Output example}
\par\smallskip
{\ttfamily <think>\newline
... the reasoning process ...\newline
</think>\newline
<answer>\newline
[Main Street](W to E)->\allowbreak turn left->\allowbreak[Park Avenue](S to N)->\allowbreak turn right->\allowbreak[Elm Street](W to E)\newline
</answer>}
\end{minipage}}}
\caption{Prompt templates for the Level 3 tasks (route-level reasoning, T10 and T11). Both use a single template and are CoT tasks. The bottom box shows an example response in a \texttt{<think>...</think><answer>...</answer>} format shared by both tasks.}
\label{fig:l3_prompts}
\end{figure*}
\paragraph{Chain-of-thought generation.}
For the CoT tasks (T8--T11), we use Gemini 3.1 Pro as both the vision-language model (VLM) generator and critic. The generator uses a temperature of 0.6, a top-$p$ of 0.8, and a maximum of 2000 completion tokens per sample.
Each generated CoT is then reviewed by the critic, which also receives the map image and the reference answer as inputs.
If the critic rejects a CoT, the sample is discarded for T8, while the generator uses the critic's feedback to revise the CoT for T9--T11. The critic uses a top-$p$ of 0.8. Per-task critic temperatures and self-reflection round limits are also listed in Table~\ref{tab:cot_settings}.

\paragraph{Entity visibility filtering.}
In the dataset construction pipeline, Qwen3-VL-235B-A22B-Instruct is used for both entity visibility filters: the first checks the entities mentioned in the query or the reference answer before CoT generation, and the second checks the entities mentioned in the generated CoT.

\begin{table}[htbp]
\centering
{\setlength{\tabcolsep}{3pt}
\begin{tabular}{llcc}
\toprule
\textbf{ID} & \textbf{Task} & \textbf{Critic temp.} & \textbf{Max rounds} \\
\midrule
T8 & AOI--Route Relation & 0.1 & 0 \\
T9 & Road Turn & 0.2 & 2 \\
T10 & Route Description & 0.2 & 3 \\
T11 & Route Planning & 0.2 & 2 \\
\bottomrule
\end{tabular}}
\caption{Per-task VLM critic settings. Critic temp.\ is the critic's sampling temperature, and Max rounds is the maximum number of self-reflection rounds per sample. For T8, failed samples are discarded rather than regenerated (i.e., 0 rounds).}
\label{tab:cot_settings}
\end{table}

\begin{table}[!htbp]
\centering
{\small
\setlength{\tabcolsep}{4pt}
\begin{tabular}{lc*{4}{w{c}{1.4em}}c}
\toprule
\multirow{2}{*}{\textbf{Task}} &
\multirow{2}{*}{\textbf{Samples}} &
\multicolumn{4}{c}{\textbf{Road segments}} &
\multirow{2}{*}{\shortstack{\textbf{Median visible}\\\textbf{length (m)}}} \\
\cmidrule(lr){3-6}
 & & \textbf{3} & \textbf{4} & \textbf{5} & \textbf{6} & \\
\midrule
T10 & 518 & 434 & 77 & 6 & 1 & 924 \\
T11 & 493 & 475 & 18 & 0 & 0 & 834 \\
\bottomrule
\end{tabular}}
\caption{Route complexity in the T10 and T11 test sets. The segment columns count routes by the number of road entries in the reference answer. Lengths are measured within the displayed map.}
\label{tab:route_complexity}
\end{table}

\section{Experimental Setup}
\label{sec:eval_protocol}
\paragraph{Training.}
Our training pipeline runs on Python~3.10.13 and CUDA~12.8, and is implemented with PyTorch~2.8.0, Transformers~4.57.6, PEFT~0.18.0, and TRL~0.28.0. Hyperparameters for both SFT and GRPO are listed in Tables~\ref{tab:hparams_sft} and~\ref{tab:hparams_grpo}. During SFT, we train a single shared LoRA adapter on the VLM's attention projections (\texttt{q\_proj}, \texttt{k\_proj}, \texttt{v\_proj}, \texttt{o\_proj}) and MLP projections (\texttt{gate\_proj}, \texttt{up\_proj}, \texttt{down\_proj}). Following SFT, we merge this adapter into the base model and train a second LoRA adapter, targeting the same projections, with GRPO on the route-level reasoning tasks (T10 and T11). All training experiments use 16$\times$ NVIDIA H100 GPUs hosted on virtual machines, with 64 CPU cores and 80~GB of RAM allocated per GPU.

\begin{table}[!tbp]
\centering
{\setlength{\tabcolsep}{6pt}
\begin{tabular}{lc}
\toprule
\textbf{Hyperparameter} & \textbf{Value} \\
\midrule
Max sequence length & 8192 \\
LoRA rank $r$ & 32 \\
LoRA $\alpha$ & 64 \\
\midrule
Optimizer & AdamW \\
Peak learning rate & $1\times10^{-4}$ \\
Min.\ learning rate & $1\times10^{-5}$ \\
LR schedule & cosine \\
Warmup & none \\
Weight decay & 0 \\
Epochs & 1 \\
\midrule
Per-device batch size & 4 \\
Gradient accumulation steps & 2 \\
GPUs & 16 \\
Total batch size & 128 \\
\midrule
Precision & bfloat16 \\
Seed & 42 \\
\bottomrule
\end{tabular}}
\caption{SFT hyperparameters.}
\label{tab:hparams_sft}
\end{table}

\begin{table}[!t]
\centering
{\setlength{\tabcolsep}{6pt}
\begin{tabular}{lc}
\toprule
\textbf{Hyperparameter} & \textbf{Value} \\
\midrule
Max sequence length & 8192 \\
LoRA rank $r$ & 32 \\
LoRA $\alpha$ & 64 \\
\midrule
Optimizer & AdamW \\
Peak learning rate & $1\times10^{-5}$ \\
LR schedule & cosine \\
Warmup & none \\
Weight decay & 0 \\
Epochs & 1 \\
\midrule
Loss normalization & token-level \\
KL penalty $\beta$ & 0 \\
Clip $\varepsilon$ & 0.2 \\
Generations per prompt & 8 \\
Rollout temperature & 1.0 \\
Rollout top-$p$ & 1.0 \\
Rollout top-$k$ & 0 \\
Max completion length & 2000 \\
\midrule
Per-device batch size & 4 \\
Gradient accumulation steps & 2 \\
GPUs & 16 \\
Total batch size & 128 \\
\midrule
Precision & bfloat16 \\
Seed & 42 \\
\bottomrule
\end{tabular}}
\caption{GRPO hyperparameters for the route-level reasoning tasks (T10--T11).}
\label{tab:hparams_grpo}
\end{table}

\begin{table}[!tbp]
\centering
{\setlength{\tabcolsep}{6pt}
\begin{tabular}{lc}
\toprule
\textbf{Setting} & \textbf{Value} \\
\midrule
Decoding & sampling \\
Temperature & 0.6 \\
Top-$p$ & 0.8 \\
Max tokens & 8192 \\
\bottomrule
\end{tabular}}
\caption{Decoding settings for the MapCogBench results reported in the main text.}
\label{tab:infer_settings}
\end{table}

\begin{figure*}[!t]
\centering
{\small
\setlength{\fboxsep}{4pt}
\setlength{\fboxrule}{0.5pt}
\noindent\fcolorbox{black!35}{black!3}{%
\begin{minipage}{0.96\textwidth}
\textbf{Claude Opus 4.6, Qwen3.7-Plus, Qwen3-VL, MapVLM (ours)}
\par\smallskip
{\ttfamily Output format: \{"bbox\_2d": [x1,y1,x2,y2], "label": "place name"\}}
\end{minipage}}

\medskip

\noindent\fcolorbox{black!35}{black!3}{%
\begin{minipage}{0.96\textwidth}
\textbf{GPT-5.4}
\par\smallskip
{\ttfamily Output format: \{"bbox\_2d": [x1,y1,x2,y2], "label": "place name"\}. All output coordinates must be normalized to the 0-1000 range.}
\end{minipage}}

\medskip

\noindent\fcolorbox{black!35}{black!3}{%
\begin{minipage}{0.96\textwidth}
\textbf{Gemini 3.1 Pro, Gemma 3}
\par\smallskip
{\ttfamily Output format: \{"bbox\_2d": [y1,x1,y2,x2], "label": "place name"\}. All output coordinates must be normalized to the 0-1000 range.}
\end{minipage}}}
\caption{Model-specific coordinate-format instructions for AOI Grounding (T5). The shared prompt content is omitted, and models with identical instructions are grouped. For models without an explicit normalization instruction, Claude outputs raw pixel coordinates, whereas the Qwen models and MapVLM natively output coordinates normalized to $[0,1000]$.}
\label{fig:coord_formats}
\end{figure*}

\paragraph{Baseline models.}
We compare MapVLM, fine-tuned from Qwen3-VL-8B-Instruct, against four proprietary and five open-source instruction-tuned baseline models. The proprietary baselines are Gemini 3.1 Pro, GPT-5.4, Claude Opus 4.6, and Qwen3.7-Plus. The open-source baselines are Qwen3-VL-8B-Instruct, Qwen3-VL-32B-Instruct, Qwen3-VL-235B-A22B-Instruct, Gemma-3-12B-it, and Gemma-3-27B-it. All baseline models are evaluated in a zero-shot setting using the same templates as MapVLM, with the sole exception of the grounding tasks (T5 and T6), which use model-specific instructions specifying the output coordinate format, as detailed in Figure~\ref{fig:coord_formats}.

\paragraph{Inference.}
We run open-source models and MapVLM locally with vLLM~0.11.1 and query proprietary models through their APIs.
As shown in Table~\ref{tab:infer_settings}, all models use a temperature of 0.6 and an output limit of 8192 tokens. We set top-$p$ to 0.8 where supported. For Qwen3.7-Plus, whose reasoning and final answer share the same output limit, we enable thinking without setting a separate thinking budget.
Each model generates one response per sample. API requests specify seed 2, and local inference uses vLLM's default seed settings.

\paragraph{Coordinate conventions for grounding (T5, T6).}
Different VLMs favor different coordinate output formats, which vary in axis order and in whether coordinates are normalized or expressed in raw pixels. Following each model's officially recommended convention, we specify the expected format in its prompt and convert all predictions to image pixel coordinates before scoring. Figure~\ref{fig:coord_formats} lists the model-specific output-format instruction for AOI Grounding (T5). For POI Grounding (T6), each model keeps its coordinate convention, but the output schema changes from a four-coordinate box (\texttt{bbox\_2d}) to a two-coordinate point (\texttt{point\_2d}).

\paragraph{Classification scoring.} For T1–T4 and T7–T9, we accept a bare label for all models if the trimmed final answer exactly matches a valid option.

\paragraph{Route-format normalization for baseline evaluation (T10, T11).}
For Route Description (T10) and Route Planning (T11), the prompt requires all models to generate routes in a fixed format in which each road name is enclosed in square brackets, as shown in Figure~\ref{fig:l3_prompts}. The evaluator relies on these brackets to extract road names. Because the baselines are evaluated in a zero-shot setting, they often omit the brackets, causing otherwise correct routes to be counted as incorrect. To avoid marking such outputs as incorrect solely due to missing brackets, we use regex matching to restore brackets around road names before evaluation. The regex only inserts the surrounding brackets and does not modify the predicted road names, their order, or the driving actions. This provides an upper bound on route-level accuracy for the baseline models.

\section{Additional Results}
\begin{table*}[!t]
\centering
{\small
\begin{tabular*}{\textwidth}{@{\extracolsep{\fill}}lcccccccccccc@{}}
\toprule
& \multicolumn{6}{c}{\textbf{Level 1}} & \multicolumn{3}{c}{\textbf{Level 2}} & \multicolumn{2}{c}{\textbf{Level 3}} & \\
\cmidrule(lr){2-7} \cmidrule(lr){8-10} \cmidrule(lr){11-12}
\multirow{2}{*}{\textbf{Model}} & \textbf{T1} & \textbf{T2} & \textbf{T3} & \textbf{T4} & \textbf{T5} & \textbf{T6} & \textbf{T7} & \textbf{T8} & \textbf{T9} & \textbf{T10} & \textbf{T11} & \multirow{2}{*}{\textbf{Avg}} \\
 & Acc. & Acc. & Acc. & Acc. & IoU & R@10 & Acc. & Acc. & Acc. & Acc. & Acc. & \\
\midrule
Qwen3-VL-4B-Instruct & 0.811 & 0.781 & 0.526 & 0.583 & 0.723 & 0.084 & 0.501 & 0.497 & 0.267 & 0.000 & 0.000 & 0.434 \\
Gemma-3-4B-it & 0.231 & 0.226 & 0.212 & 0.282 & 0.054 & 0.000 & 0.139 & 0.505 & 0.255 & 0.000 & 0.000 & 0.173 \\
\bottomrule
\end{tabular*}}
\caption{Zero-shot results for two additional 4B models on MapCogBench. Avg is the mean over the 11 tasks.}
\label{tab:zero_shot_4b}
\end{table*}

\begin{table*}[!t]
\centering
{\small
\begin{tabular*}{\textwidth}{@{\extracolsep{\fill}}lcccccccccccc@{}}
\toprule
& \multicolumn{6}{c}{\textbf{Level 1}} & \multicolumn{3}{c}{\textbf{Level 2}} & \multicolumn{2}{c}{\textbf{Level 3}} & \\
\cmidrule(lr){2-7} \cmidrule(lr){8-10} \cmidrule(lr){11-12}
\multirow{2}{*}{\textbf{Backbone}} & \textbf{T1} & \textbf{T2} & \textbf{T3} & \textbf{T4} & \textbf{T5} & \textbf{T6} & \textbf{T7} & \textbf{T8} & \textbf{T9} & \textbf{T10} & \textbf{T11} & \multirow{2}{*}{\textbf{Avg}} \\
 & Acc. & Acc. & Acc. & Acc. & IoU & R@10 & Acc. & Acc. & Acc. & Acc. & Acc. & \\
\midrule
Qwen3-VL-4B & 0.984 & 0.956 & 0.989 & 0.989 & 0.871 & 0.808 & 0.877 & 0.921 & 0.930 & 0.699 & 0.661 & 0.880 \\
Qwen3-VL-8B & 0.983 & 0.954 & 0.990 & 0.989 & 0.869 & 0.806 & 0.868 & 0.947 & 0.940 & 0.724 & 0.659 & 0.884 \\
Qwen3-VL-32B & 0.987 & 0.956 & 0.994 & 0.989 & 0.887 & 0.806 & 0.904 & 0.979 & 0.977 & 0.820 & 0.738 & 0.912 \\
\midrule
Gemma-3-4B & 0.974 & 0.949 & 0.986 & 0.983 & 0.823 & 0.566 & 0.854 & 0.842 & 0.880 & 0.270 & 0.477 & 0.782 \\
Gemma-3-12B & 0.982 & 0.953 & 0.984 & 0.984 & 0.848 & 0.636 & 0.874 & 0.961 & 0.948 & 0.510 & 0.566 & 0.840 \\
\bottomrule
\end{tabular*}}
\caption{Results after unified SFT for different model sizes in the Qwen3-VL and Gemma 3 families. Avg is the mean over the 11 tasks.}
\label{tab:sft_by_size}
\end{table*}

\subsection{Results across Model Families and Sizes}

\paragraph{Additional Zero-Shot Baselines.} To extend our zero-shot comparison to 4B models, we evaluate \mbox{Qwen3-VL-4B-Instruct} and \mbox{Gemma-3-4B-it} on MapCogBench. Table~\ref{tab:zero_shot_4b} reports their per-task results.

\paragraph{SFT Results by Model Size.} Table~\ref{tab:sft_by_size} reports results after unified SFT for three Qwen3-VL models (4B, 8B, and 32B) and two Gemma 3 models (4B and 12B). For each backbone, we train a LoRA adapter ($r=32$, $\alpha=64$) for one epoch on a shuffled mixture of training samples from all 11 tasks. Within each family, the average score increases with backbone size.

\subsection{Results across SFT LoRA Ranks}
Table~\ref{tab:sft_lora_rank} compares the SFT models with their corresponding SFT+GRPO variants on all 11 tasks. We train the SFT models at four LoRA ranks ($r \in \{16,32,64,128\}$), with $\alpha=2r$ for each rank. For each SFT model, we merge its adapter into the backbone and then use GRPO to train a new LoRA adapter, with $r=32$ and $\alpha=64$ in all four settings. Increasing the SFT rank generally improves performance on the Level 2 and Level 3 tasks, while performance on the Level 1 tasks changes little. At every rank, SFT+GRPO further improves over the corresponding SFT model on the route-level reasoning tasks (T10 and T11). This shows that GRPO remains effective even as the SFT baseline becomes stronger, rather than being limited to the $r=32$ setting used in the main text.

\begin{table*}[!t]
\centering
{\small
\begin{tabular*}{\textwidth}{@{\extracolsep{\fill}}clcccccccccccc@{}}
\toprule
& & \multicolumn{6}{c}{\textbf{Level 1}} & \multicolumn{3}{c}{\textbf{Level 2}} & \multicolumn{2}{c}{\textbf{Level 3}} & \\
\cmidrule(lr){3-8} \cmidrule(lr){9-11} \cmidrule(lr){12-13}
\multirow{2}{*}{\textbf{Rank}} & \multirow{2}{*}{\textbf{Stage}} & \textbf{T1} & \textbf{T2} & \textbf{T3} & \textbf{T4} & \textbf{T5} & \textbf{T6} & \textbf{T7} & \textbf{T8} & \textbf{T9} & \textbf{T10} & \textbf{T11} & \multirow{2}{*}{\textbf{Avg}} \\
 & & Acc. & Acc. & Acc. & Acc. & IoU & R@10 & Acc. & Acc. & Acc. & Acc. & Acc. & \\
\midrule
\multirow{2}{*}{16}  & SFT     & 0.982 & 0.955 & 0.988 & 0.984 & 0.867 & 0.804 & 0.868 & 0.903 & 0.912 & 0.695 & 0.651 & 0.873 \\
                     & +\,GRPO & 0.982 & 0.951 & 0.986 & 0.985 & 0.869 & 0.804 & 0.868 & 0.929 & 0.940 & 0.741 & 0.706 & 0.887 \\
\midrule
\multirow{2}{*}{32}  & SFT     & 0.983 & 0.954 & 0.990 & 0.989 & 0.869 & 0.806 & 0.868 & 0.947 & 0.940 & 0.724 & 0.659 & 0.884 \\
                     & +\,GRPO & 0.982 & 0.954 & 0.990 & 0.991 & 0.874 & 0.802 & 0.876 & 0.955 & 0.937 & 0.770 & 0.720 & 0.896 \\
\midrule
\multirow{2}{*}{64}  & SFT     & 0.986 & 0.956 & 0.990 & 0.990 & 0.872 & 0.802 & 0.878 & 0.953 & 0.943 & 0.761 & 0.692 & 0.893 \\
                     & +\,GRPO & 0.984 & 0.955 & 0.989 & 0.989 & 0.873 & 0.802 & 0.882 & 0.968 & 0.952 & 0.784 & 0.767 & 0.904 \\
\midrule
\multirow{2}{*}{128} & SFT     & 0.987 & 0.951 & 0.990 & 0.986 & 0.876 & 0.806 & 0.889 & 0.958 & 0.963 & 0.782 & 0.688 & 0.898 \\
                     & +\,GRPO & 0.986 & 0.954 & 0.990 & 0.986 & 0.879 & 0.806 & 0.896 & 0.974 & 0.973 & 0.803 & 0.761 & 0.910 \\
\bottomrule
\end{tabular*}}
\caption{Full 11-task results for SFT and SFT+GRPO across SFT LoRA ranks on Qwen3-VL-8B. Per-task metrics are shown under each task ID: Acc.\ is accuracy, IoU is used for T5, and R@10 is Recall@10 for T6. Avg is the mean over the 11 tasks. $r=32$ is the default SFT rank used in the main text.}
\label{tab:sft_lora_rank}
\end{table*}

\subsection{Single-Level versus Joint Training}
We compare single-level training, in which a model is trained only on tasks from one capability level, with joint training across all levels, implemented by pooling samples from L1--L3 and uniformly shuffling them throughout a single training stage. As Table~\ref{tab:single_vs_mixed} shows, models trained on a single level retain strong performance on that level but transfer poorly to unseen levels. In particular, the L1-only and L2-only models produce essentially no correct routes on the L3 tasks. Training all levels together substantially improves the overall performance on both backbones. The all-level model reaches an average of 0.884, compared with at most 0.610 under single-level training on Qwen3-VL-8B, and 0.840, compared with at most 0.570 on Gemma-3-12B. These findings indicate that training all levels together can yield a stronger unified model than training each level in isolation.

\begin{table*}[!t]
\centering
{\small
\begin{tabular}{lcccccccccccc}
\toprule
& \multicolumn{6}{c}{\textbf{Level 1}} & \multicolumn{3}{c}{\textbf{Level 2}} & \multicolumn{2}{c}{\textbf{Level 3}} & \\
\cmidrule(lr){2-7} \cmidrule(lr){8-10} \cmidrule(lr){11-12}
\multirow{2}{*}{\textbf{Training levels}} & \textbf{T1} & \textbf{T2} & \textbf{T3} & \textbf{T4} & \textbf{T5} & \textbf{T6} & \textbf{T7} & \textbf{T8} & \textbf{T9} & \textbf{T10} & \textbf{T11} & \multirow{2}{*}{\textbf{Avg}} \\
 & Acc. & Acc. & Acc. & Acc. & IoU & R@10 & Acc. & Acc. & Acc. & Acc. & Acc. & \\
\midrule
\multicolumn{13}{l}{\hspace*{3pt}\textit{Qwen3-VL-8B}} \\
\addlinespace[2pt]
L1 only & \cellcolor{levelshade}0.987 & \cellcolor{levelshade}0.958 & \cellcolor{levelshade}0.990 & \cellcolor{levelshade}0.986 & \cellcolor{levelshade}0.872 & \cellcolor{levelshade}0.798 & 0.383 & 0.471 & 0.267 & 0.000 & 0.000 & 0.610 \\
L2 only & 0.834 & 0.794 & 0.680 & 0.708 & 0.647 & 0.248 & \cellcolor{levelshade}0.854 & \cellcolor{levelshade}0.882 & \cellcolor{levelshade}0.897 & 0.000 & 0.000 & 0.595 \\
L3 only & 0.797 & 0.749 & 0.614 & 0.501 & 0.640 & 0.094 & 0.535 & 0.500 & 0.368 & \cellcolor{levelshade}0.546 & \cellcolor{levelshade}0.572 & 0.538 \\
\cmidrule(lr){1-13}
All levels (mixed) & 0.983 & 0.954 & 0.990 & 0.989 & 0.869 & 0.806 & 0.868 & 0.947 & 0.940 & 0.724 & 0.659 & \textbf{0.884} \\
\midrule
\multicolumn{13}{l}{\hspace*{3pt}\textit{Gemma-3-12B}} \\
\addlinespace[2pt]
L1 only & \cellcolor{levelshade}0.972 & \cellcolor{levelshade}0.940 & \cellcolor{levelshade}0.985 & \cellcolor{levelshade}0.981 & \cellcolor{levelshade}0.868 & \cellcolor{levelshade}0.654 & 0.243 & 0.371 & 0.255 & 0.000 & 0.000 & 0.570 \\
L2 only & 0.659 & 0.631 & 0.720 & 0.751 & 0.050 & 0.000 & \cellcolor{levelshade}0.842 & \cellcolor{levelshade}0.889 & \cellcolor{levelshade}0.875 & 0.014 & 0.002 & 0.494 \\
L3 only & 0.673 & 0.624 & 0.557 & 0.505 & 0.029 & 0.000 & 0.355 & 0.495 & 0.357 & \cellcolor{levelshade}0.237 & \cellcolor{levelshade}0.424 & 0.387 \\
\cmidrule(lr){1-13}
All levels (mixed) & 0.982 & 0.953 & 0.984 & 0.984 & 0.848 & 0.636 & 0.874 & 0.961 & 0.948 & 0.510 & 0.566 & \textbf{0.840} \\
\bottomrule
\end{tabular}}
\caption{Single-level training versus joint training across all levels on Qwen3-VL-8B and Gemma-3-12B, evaluated across all 11 tasks. Joint training mixes samples from L1--L3 with uniform shuffling. Per-task metrics are shown under each task ID: Acc.\ is accuracy, IoU is used for T5, and R@10 is Recall@10 for T6. Avg is the mean over all 11 tasks, and bold indicates the highest Avg for each backbone. For each single-level row, gray shading marks the tasks from its training level.}
\label{tab:single_vs_mixed}
\end{table*}

\begin{table*}[!t]
\centering
\begin{subtable}[t]{\columnwidth}
\centering
{\setlength{\tabcolsep}{3pt}
\begin{tabular}{lrcc}
\toprule
\textbf{Training data} & \textbf{Samples} & \textbf{T10} & \textbf{T11} \\
\midrule
L3                    & 26K  & 0.237 & 0.424 \\
\midrule[\cmidrulewidth]
L1 + L3               & 486K & 0.363 & 0.533 \\
L1 (downsampled) + L3 & 177K & 0.290 & 0.507 \\
L2 + L3               & 138K & 0.440 & 0.525 \\
\midrule[\cmidrulewidth]
L1 + L2 + L3          & 600K & \textbf{0.510} & \textbf{0.566} \\
\bottomrule
\end{tabular}}
\subcaption{Transfer to route-level reasoning (L3), evaluated on Route Description (T10) and Route Planning (T11).}
\label{tab:transfer_gemma}
\end{subtable}\hfill
\begin{subtable}[t]{\columnwidth}
\centering
\begin{tabular}{lccc}
\toprule
\textbf{Training data} & \textbf{T7} & \textbf{T8} & \textbf{T9} \\
\midrule
L2      & 0.842 & 0.889 & 0.875 \\
\midrule[\cmidrulewidth]
L1 + L2 & \textbf{0.877} & \textbf{0.939} & \textbf{0.915} \\
\bottomrule
\end{tabular}
\subcaption{Transfer to relational understanding (L2), evaluated on AOI Relation, AOI--Route Relation, and Road Turn (T7--T9).}
\label{tab:transfer_l2_gemma}
\end{subtable}
\caption{Transfer from lower to higher levels on Gemma-3-12B. Accuracy is reported for all tasks.}
\label{tab:transfer_both_gemma}
\end{table*}

\begin{table*}[!t]
\vspace*{2pt}
\centering
\begin{subtable}[t]{\columnwidth}
\centering
{\small
\setlength{\tabcolsep}{2pt}
\begin{tabular}{lcccccc}
\toprule
\textbf{Training data} & \textbf{T1} & \textbf{T2} & \textbf{T3} & \textbf{T4} & \textbf{T5} & \textbf{T6} \\
\midrule
\multicolumn{7}{l}{\hspace*{3pt}\textit{Qwen3-VL-8B}} \\
\addlinespace[2pt]
L1 only      & 0.987 & 0.958 & 0.990 & 0.986 & 0.872 & 0.798 \\
\cmidrule(lr){1-7}
L1 + L2      & 0.984 & 0.957 & 0.989 & 0.986 & 0.874 & 0.800 \\
L1 + L3      & 0.987 & 0.956 & 0.991 & 0.988 & 0.871 & 0.806 \\
L1 + L2 + L3 & 0.983 & 0.954 & 0.990 & 0.989 & 0.869 & 0.806 \\
\cmidrule(lr){1-7}
$\Delta_{\max}$ & -0.001 & -0.001 & +0.001 & +0.003 & +0.002 & +0.008 \\
\midrule
\multicolumn{7}{l}{\hspace*{3pt}\textit{Gemma-3-12B}} \\
\addlinespace[2pt]
L1 only      & 0.972 & 0.940 & 0.985 & 0.981 & 0.868 & 0.654 \\
\cmidrule(lr){1-7}
L1 + L2      & 0.977 & 0.948 & 0.989 & 0.984 & 0.852 & 0.654 \\
L1 + L3      & 0.979 & 0.943 & 0.988 & 0.983 & 0.855 & 0.636 \\
L1 + L2 + L3 & 0.982 & 0.953 & 0.984 & 0.984 & 0.848 & 0.636 \\
\cmidrule(lr){1-7}
$\Delta_{\max}$ & +0.009 & +0.013 & +0.004 & +0.003 & -0.013 & 0.000 \\
\bottomrule
\end{tabular}}
\subcaption{Effect on the L1 tasks (T1--T6) of adding L2, L3, or both to L1 training. For each task, $\Delta_{\max}$ is the maximum score among L1 + L2, L1 + L3, and L1 + L2 + L3 minus the L1-only score. Metrics are accuracy except IoU for T5 and Recall@10 for T6.}
\label{tab:reverse_l1}
\end{subtable}\hfill
\begin{subtable}[t]{\columnwidth}
\centering
\begin{tabular}{lccc}
\toprule
\textbf{Training data} & \textbf{T7} & \textbf{T8} & \textbf{T9} \\
\midrule
\multicolumn{4}{l}{\hspace*{3pt}\textit{Qwen3-VL-8B}} \\
\addlinespace[2pt]
L2 only & 0.854 & 0.882 & 0.897 \\
L2 + L3 & 0.844 & 0.905 & 0.908 \\
\cmidrule(lr){1-4}
$\Delta$ & -0.011 & +0.024 & +0.012 \\
\midrule
\multicolumn{4}{l}{\hspace*{3pt}\textit{Gemma-3-12B}} \\
\addlinespace[2pt]
L2 only & 0.842 & 0.889 & 0.875 \\
L2 + L3 & 0.832 & 0.929 & 0.883 \\
\cmidrule(lr){1-4}
$\Delta$ & -0.010 & +0.039 & +0.008 \\
\bottomrule
\end{tabular}
\subcaption{Effect on the L2 tasks (T7--T9) of adding L3 to L2 training. $\Delta$ is the L2 + L3 score minus the L2-only score. All metrics are accuracy.}
\label{tab:reverse_l2}
\end{subtable}
\caption{Effect of adding higher-level tasks to lower-level training on both backbones.}
\label{tab:reverse_both}
\end{table*}

\begin{table*}[!t]
\centering
\begin{subtable}[t]{\textwidth}
\centering
{\small
\setlength{\tabcolsep}{2pt}
\begin{tabular*}{\linewidth}{@{\extracolsep{\fill}}lcccccc@{}}
\toprule
\textbf{Backbone} & \textbf{T1} & \textbf{T2} & \textbf{T3} & \textbf{T4} & \textbf{T5} & \textbf{T6} \\
\midrule
\textit{Qwen3-VL-8B} & $-0.0004 \pm 0.0006$ & $+0.0009 \pm 0.0028$ & $0.0000 \pm 0.0022$ & $+0.0013 \pm 0.0022$ & $+0.0007 \pm 0.0027$ & $+0.0033 \pm 0.0012$ \\
\textit{Gemma-3-12B} & $+0.0020 \pm 0.0018$ & $+0.0136 \pm 0.0048$ & $+0.0004 \pm 0.0026$ & $+0.0017 \pm 0.0019$ & $-0.0149 \pm 0.0028$ & $-0.0167 \pm 0.0050$ \\
\bottomrule
\end{tabular*}}
\subcaption{Effect on the L1 tasks (T1--T6) of adding L2, L3, or both to L1 training. Values are the mean $\pm$ sample standard deviation of $\Delta_{\max}$, the best joint-training score minus the L1-only score.}
\label{tab:reverse_l1_seeds}
\end{subtable}\par\medskip

\begin{subtable}[t]{0.68\textwidth}
\centering
{\small
\setlength{\tabcolsep}{2pt}
\begin{tabular*}{\linewidth}{@{\extracolsep{\fill}}lccc@{}}
\toprule
\textbf{Backbone} & \textbf{T7} & \textbf{T8} & \textbf{T9} \\
\midrule
\textit{Qwen3-VL-8B} & $-0.0069 \pm 0.0035$ & $-0.0105 \pm 0.0173$ & $+0.0006 \pm 0.0100$ \\
\textit{Gemma-3-12B} & $-0.0044 \pm 0.0054$ & $+0.0298 \pm 0.0316$ & $+0.0178 \pm 0.0108$ \\
\bottomrule
\end{tabular*}}
\subcaption{Effect on the L2 tasks (T7--T9) of adding L3 to L2 training. Values are the mean $\pm$ sample standard deviation of $\Delta$, the L2 + L3 accuracy minus the L2-only accuracy.}
\label{tab:reverse_l2_seeds}
\end{subtable}
\caption{Higher-to-lower effects across three training seeds.}
\label{tab:reverse_seeds}
\end{table*}

\begin{table*}[!t]
\centering
{\small
\begin{tabular*}{\textwidth}{@{\extracolsep{\fill}}lcccccccccccc@{}}
\toprule
& \multicolumn{6}{c}{\textbf{Level 1}} & \multicolumn{3}{c}{\textbf{Level 2}} & \multicolumn{2}{c}{\textbf{Level 3}} & \\
\cmidrule(lr){2-7} \cmidrule(lr){8-10} \cmidrule(lr){11-12}
\multirow{2}{*}{\textbf{Configuration}} & \textbf{T1} & \textbf{T2} & \textbf{T3} & \textbf{T4} & \textbf{T5} & \textbf{T6} & \textbf{T7} & \textbf{T8} & \textbf{T9} & \textbf{T10} & \textbf{T11} & \multirow{2}{*}{\textbf{Avg}} \\
 & Acc. & Acc. & Acc. & Acc. & IoU & R@10 & Acc. & Acc. & Acc. & Acc. & Acc. & \\
\midrule
\multicolumn{13}{@{}l}{\hspace*{3pt}\textit{Training schedule}} \\
\addlinespace[2pt]
Shuffle (default)   & 0.983 & 0.954 & 0.990 & 0.989 & 0.869 & 0.806 & 0.868 & 0.947 & 0.940 & 0.724 & 0.659 & 0.884 \\
Curriculum          & 0.969 & 0.941 & 0.978 & 0.969 & 0.848 & 0.792 & 0.823 & 0.768 & 0.622 & 0.380 & 0.495 & 0.780 \\
~~+ phase warmup    & 0.969 & 0.942 & 0.970 & 0.971 & 0.848 & 0.776 & 0.821 & 0.768 & 0.568 & 0.400 & 0.477 & 0.774 \\
Anti-curriculum     & 0.984 & 0.956 & 0.991 & 0.988 & 0.873 & 0.804 & 0.639 & 0.621 & 0.582 & 0.048 & 0.000 & 0.681 \\
\midrule
\multicolumn{13}{@{}l}{\hspace*{3pt}\textit{Replay fraction into the final L3 phase}} \\
\addlinespace[2pt]
0.2 & 0.986 & 0.951 & 0.990 & 0.986 & 0.873 & 0.800 & 0.849 & 0.858 & 0.827 & 0.600 & 0.588 & 0.846 \\
0.4 & 0.984 & 0.953 & 0.991 & 0.984 & 0.879 & 0.800 & 0.863 & 0.916 & 0.892 & 0.645 & 0.615 & 0.866 \\
0.6 & 0.987 & 0.955 & 0.989 & 0.986 & 0.881 & 0.808 & 0.866 & 0.889 & 0.913 & 0.672 & 0.653 & 0.873 \\
0.8 & 0.987 & 0.956 & 0.991 & 0.985 & 0.885 & 0.808 & 0.866 & 0.950 & 0.953 & 0.716 & 0.651 & 0.886 \\
\midrule
\multicolumn{13}{@{}l}{\hspace*{3pt}\textit{Capability isolation (training levels)}} \\
\addlinespace[2pt]
L1 only               & 0.987 & 0.958 & 0.990 & 0.986 & 0.872 & 0.798 & 0.383 & 0.471 & 0.267 & 0.000 & 0.000 & 0.610 \\
L2 only               & 0.834 & 0.794 & 0.680 & 0.708 & 0.647 & 0.248 & 0.854 & 0.882 & 0.897 & 0.000 & 0.000 & 0.595 \\
L3 only               & 0.797 & 0.749 & 0.614 & 0.501 & 0.640 & 0.094 & 0.535 & 0.500 & 0.368 & 0.546 & 0.572 & 0.538 \\
L1 + L2               & 0.984 & 0.957 & 0.989 & 0.986 & 0.874 & 0.800 & 0.885 & 0.939 & 0.943 & 0.000 & 0.000 & 0.760 \\
L1 + L3               & 0.987 & 0.956 & 0.991 & 0.988 & 0.871 & 0.806 & 0.407 & 0.529 & 0.355 & 0.689 & 0.643 & 0.748 \\
L1 (downsampled) + L3 & 0.977 & 0.946 & 0.985 & 0.984 & 0.839 & 0.802 & 0.521 & 0.513 & 0.347 & 0.681 & 0.627 & 0.747 \\
L2 + L3               & 0.825 & 0.787 & 0.693 & 0.709 & 0.620 & 0.216 & 0.844 & 0.905 & 0.908 & 0.691 & 0.651 & 0.714 \\
\bottomrule
\end{tabular*}}
\caption{Full 11-task results for the Qwen3-VL-8B training-configuration ablations (training schedule, replay fraction, and capability isolation). Per-task metrics are shown under each task ID: Acc.\ is accuracy, IoU is used for T5, and R@10 is Recall@10 for T6. Avg is the mean over the 11 tasks. The Shuffle row is the default unified model and also serves as the all-levels (L1 + L2 + L3) condition in the capability-isolation block.}
\label{tab:full_qwen}
\end{table*}

\begin{table*}[!t]
\centering
{\small
\begin{tabular*}{\textwidth}{@{\extracolsep{\fill}}lcccccccccccc@{}}
\toprule
& \multicolumn{6}{c}{\textbf{Level 1}} & \multicolumn{3}{c}{\textbf{Level 2}} & \multicolumn{2}{c}{\textbf{Level 3}} & \\
\cmidrule(lr){2-7} \cmidrule(lr){8-10} \cmidrule(lr){11-12}
\multirow{2}{*}{\textbf{Configuration}} & \textbf{T1} & \textbf{T2} & \textbf{T3} & \textbf{T4} & \textbf{T5} & \textbf{T6} & \textbf{T7} & \textbf{T8} & \textbf{T9} & \textbf{T10} & \textbf{T11} & \multirow{2}{*}{\textbf{Avg}} \\
 & Acc. & Acc. & Acc. & Acc. & IoU & R@10 & Acc. & Acc. & Acc. & Acc. & Acc. & \\
\midrule
\multicolumn{13}{@{}l}{\hspace*{3pt}\textit{Training schedule}} \\
\addlinespace[2pt]
Shuffle (default)   & 0.982 & 0.953 & 0.984 & 0.984 & 0.848 & 0.636 & 0.874 & 0.961 & 0.948 & 0.510 & 0.566 & 0.840 \\
Curriculum          & 0.964 & 0.933 & 0.974 & 0.974 & 0.525 & 0.096 & 0.797 & 0.687 & 0.712 & 0.162 & 0.268 & 0.645 \\
~~+ phase warmup    & 0.961 & 0.941 & 0.973 & 0.953 & 0.577 & 0.100 & 0.813 & 0.484 & 0.687 & 0.120 & 0.262 & 0.624 \\
Anti-curriculum     & 0.977 & 0.946 & 0.988 & 0.984 & 0.867 & 0.692 & 0.530 & 0.513 & 0.392 & 0.000 & 0.000 & 0.626 \\
\midrule
\multicolumn{13}{@{}l}{\hspace*{3pt}\textit{Replay fraction into the final L3 phase}} \\
\addlinespace[2pt]
0.2 & 0.981 & 0.952 & 0.989 & 0.989 & 0.874 & 0.648 & 0.854 & 0.871 & 0.887 & 0.351 & 0.406 & 0.800 \\
0.4 & 0.982 & 0.956 & 0.990 & 0.988 & 0.895 & 0.672 & 0.858 & 0.911 & 0.922 & 0.450 & 0.450 & 0.825 \\
0.6 & 0.982 & 0.951 & 0.988 & 0.984 & 0.890 & 0.682 & 0.871 & 0.958 & 0.937 & 0.442 & 0.491 & 0.834 \\
0.8 & 0.978 & 0.953 & 0.990 & 0.989 & 0.900 & 0.686 & 0.876 & 0.953 & 0.955 & 0.486 & 0.519 & 0.844 \\
\midrule
\multicolumn{13}{@{}l}{\hspace*{3pt}\textit{Capability isolation (training levels)}} \\
\addlinespace[2pt]
L1 only               & 0.972 & 0.940 & 0.985 & 0.981 & 0.868 & 0.654 & 0.243 & 0.371 & 0.255 & 0.000 & 0.000 & 0.570 \\
L2 only               & 0.659 & 0.631 & 0.720 & 0.751 & 0.050 & 0.000 & 0.842 & 0.889 & 0.875 & 0.014 & 0.002 & 0.494 \\
L3 only               & 0.673 & 0.624 & 0.557 & 0.505 & 0.029 & 0.000 & 0.355 & 0.495 & 0.357 & 0.237 & 0.424 & 0.387 \\
L1 + L2               & 0.977 & 0.948 & 0.989 & 0.984 & 0.852 & 0.654 & 0.877 & 0.939 & 0.915 & 0.012 & 0.000 & 0.741 \\
L1 + L3               & 0.979 & 0.943 & 0.988 & 0.983 & 0.855 & 0.636 & 0.264 & 0.482 & 0.395 & 0.363 & 0.533 & 0.674 \\
L1 (downsampled) + L3 & 0.972 & 0.945 & 0.974 & 0.973 & 0.647 & 0.262 & 0.344 & 0.484 & 0.378 & 0.290 & 0.507 & 0.616 \\
L2 + L3               & 0.658 & 0.635 & 0.713 & 0.690 & 0.051 & 0.008 & 0.832 & 0.929 & 0.883 & 0.440 & 0.525 & 0.579 \\
\bottomrule
\end{tabular*}}
\caption{Full 11-task results for the Gemma-3-12B training-configuration ablations (training schedule, replay fraction, and capability isolation). Per-task metrics are shown under each task ID: Acc.\ is accuracy, IoU is used for T5, and R@10 is Recall@10 for T6. Avg is the mean over the 11 tasks. The Shuffle row is the default unified model and also serves as the all-levels (L1 + L2 + L3) condition in the capability-isolation block.}
\label{tab:full_gemma}
\end{table*}

\subsection{Cross-Level Transfer: Replication and Asymmetry}
In the main text, we show transfer from lower-level tasks to higher-level tasks on Qwen3-VL-8B by comparing training on a higher level alone with training that also includes tasks from a lower level. Here we repeat these comparisons on Gemma-3-12B to assess generalization across backbones, and test whether adding higher-level tasks improves lower-level performance on both backbones.

\paragraph{Replication on Gemma-3-12B.}
As shown in Table~\ref{tab:transfer_gemma}, adding either L1 or L2 tasks to L3 training improves both the route-level reasoning tasks, while training on all three levels yields the best results. Because L1 provides far more training samples than L2, we also downsample the L1 set to a size comparable to L2, and it still improves both the L3 tasks, indicating that the gain is not solely due to L1's larger sample count. Table~\ref{tab:transfer_l2_gemma} further shows that adding L1 tasks to L2 training improves all three relational understanding tasks. Together, these results show that the lower-to-higher transfer observed on Qwen3-VL-8B also holds on Gemma-3-12B for both relational understanding and route-level reasoning capabilities.

\paragraph{Higher-to-Lower Effects.}
Table~\ref{tab:reverse_l1} shows that adding tasks from L2, L3, or both to L1 training leaves performance on the L1 tasks essentially unchanged, and Table~\ref{tab:reverse_l2} shows that adding L3 tasks to L2 training produces only small and inconsistent changes on the L2 tasks. Together, these results suggest an asymmetry in cross-level transfer: lower-level tasks improve higher-level performance, whereas the reverse effects are limited and inconsistent.

\paragraph{Results across training seeds.}
We extend the original experiments to three training seeds to investigate whether the observed asymmetry holds across runs. Here, we switch from sampling to greedy decoding to avoid introducing \mbox{randomness} during evaluation. Table~\ref{tab:reverse_seeds} reports the mean and sample standard deviation of the per-task score differences across seeds. Across all three seeds, adding higher-level tasks yields limited gains on lower-level tasks. The best joint-training scores remain close to the L1-only scores, while adding L3 to L2 training yields mixed results, with several task-level effects changing sign across seeds.

\subsection{Training Schedule Analyses}
\label{app:schedule}

The main text shows that the lower-to-higher curriculum training underperforms joint training, especially on the L3 tasks. Here we focus on Qwen3-VL-8B to examine how these training schedules affect performance on the route-level tasks (T10 and T11).

\paragraph{Lower-to-higher curriculum.}
As shown in Table~\ref{tab:full_qwen}, training only on the two L3 tasks, Route Description (T10) and Route Planning (T11), reaches 0.546 and 0.572, respectively. Joint training instead mixes tasks from L1--L3 throughout training and raises the two accuracies to 0.724 and 0.659, showing that concurrent lower-level training benefits the route-level performance. By contrast, the lower-to-higher curriculum trains L3 in a final phase, after completing the L1 and L2 phases, and reaches 0.380 and 0.495, even below L3-only training and well below joint training. Replaying lower-level data during the final L3 phase improves the route-level performance, further supporting the benefit of concurrent lower-level exposure.

\paragraph{Anti-curriculum.}
The anti-curriculum reverses the phase order, training L3 before L2 and L1 without revisiting the route-level tasks. As shown in Table~\ref{tab:full_qwen}, the anti-curriculum ends at 0.048 and 0.000 on T10 and T11, far below the 0.546 and 0.572 obtained by L3-only training. Because two lower-level phases follow L3 in this schedule, the near-zero route-level results are consistent with forgetting during subsequent training. This differs from the lower-to-higher curriculum, where L3 is trained last.

\subsection{Full Results across Training Configurations}
Tables~\ref{tab:full_qwen} and~\ref{tab:full_gemma} report the full 11-task results for the training-schedule, replay-fraction, and capability-isolation ablations on Qwen3-VL-8B and Gemma-3-12B, respectively.

The patterns on Gemma-3-12B match those on Qwen3-VL-8B: single-level models perform poorly outside their trained level, uniform shuffling outperforms both phased schedules because the curriculum and anti-curriculum degrade the upper-level performance, and replaying the lower-level tasks recovers most of the route-level accuracy as the fraction increases.

\newpage
\subsection{Evaluation on External Benchmarks}
\label{app:external_benchmarks}

\paragraph{Evaluation without target adaptation.}
We evaluate \mbox{Qwen3-VL-8B-Instruct}, MapVLM (SFT), and MapVLM (SFT+GRPO) on MMStar~\cite{chen2024mmstar}, MapEval-Visual~\cite{dihan2025mapeval}, and MapBench~\cite{xing2025mapbench} without additional training on the target datasets. We use greedy decoding with an 8192-token output limit for MMStar and MapEval-Visual. All MapBench evaluations use greedy decoding with a 2048-token output limit and a repetition penalty of 1.10. As shown in Table~\ref{tab:external_no_adaptation}, the three models achieve similar accuracy on MMStar (63.27--63.80\%), suggesting that map-specific training largely preserves general vision-language abilities. On MapEval-Visual, the base model achieves 56.0\% accuracy, while MapVLM achieves 52.5\% after SFT and 54.0\% after SFT+GRPO. On MapBench, MapVLM (SFT) outperforms the base model on both metrics, and MapVLM (SFT+GRPO) achieves the highest success rate (SR) and the lowest mean normalized dynamic time warping (NDTW) distance. These results support cross-style generalization in route tracing.

\twocolumn[{%
\begin{minipage}{\textwidth}
\centering
{\small
\setlength{\tabcolsep}{3pt}
\begin{tabular*}{\linewidth}{@{\extracolsep{\fill}}lcccc@{}}
\toprule
 & \textbf{MMStar} & \textbf{MapEval-Visual} & \multicolumn{2}{c}{\textbf{MapBench}} \\
\cmidrule(l){4-5}
\textbf{Model} & Acc. (\%) $\uparrow$ & Acc. (\%) $\uparrow$ & SR (\%) $\uparrow$ & Mean NDTW $\downarrow$ \\
\midrule
Qwen3-VL-8B-Instruct & 63.27 & \textbf{56.00} & 91.08 & 7.05 \\
MapVLM (SFT) & 63.60 & 52.50 & 91.91 & 4.19 \\
MapVLM (SFT+GRPO) & \textbf{63.80} & 54.00 & \textbf{95.10} & \textbf{2.54} \\
\bottomrule
\end{tabular*}}
\captionof{table}{Performance on external benchmarks without target adaptation. Following MapTrace, success rate (SR) is the percentage of test examples for which the predicted route can be parsed and yields a finite normalized dynamic time warping (NDTW) distance. Mean NDTW is computed over these examples for each model.}
\label{tab:external_no_adaptation}
\end{minipage}\par\medskip
\begin{minipage}[t]{\columnwidth}
\paragraph{Adaptation on MapTrace20K.}
We fine-tune Qwen3-VL-8B-Instruct and MapVLM (SFT) separately on MapTrace20K~\cite{panagopoulou2025maptrace} using the same preprocessing and LoRA training settings. Table~\ref{tab:external_maptrace_adaptation} shows that after fine-tuning, the model initialized from MapVLM (SFT) achieves a higher SR and a lower mean NDTW on MapBench than the one initialized from Qwen3-VL-8B-Instruct. These results suggest that MapVLM (SFT) can serve as a stronger initialization for downstream route tracing.
\end{minipage}\hfill
\begin{minipage}[t]{\columnwidth}
\vspace{0pt}
\centering
{\small
\setlength{\tabcolsep}{3pt}
\begin{tabular*}{\linewidth}{@{\extracolsep{\fill}}lcc@{}}
\toprule
 & \multicolumn{2}{c}{\textbf{MapBench}} \\
\cmidrule(l){2-3}
\textbf{Initialization} & SR (\%) $\uparrow$ & Mean NDTW $\downarrow$ \\
\midrule
Qwen3-VL-8B-Instruct & 81.78 & 3.23 \\
MapVLM (SFT) & \textbf{88.09} & \textbf{2.93} \\
\bottomrule
\end{tabular*}}
\captionof{table}{MapBench results after fine-tuning on MapTrace20K. Each row identifies the checkpoint used to initialize fine-tuning.}
\label{tab:external_maptrace_adaptation}
\end{minipage}\par
}]

\section{Example Cases}
\label{sec:examples}
\begin{figure*}[!tbp]
\centering
\begin{subfigure}[b]{0.62\textwidth}
\centering
\includegraphics[width=\textwidth]{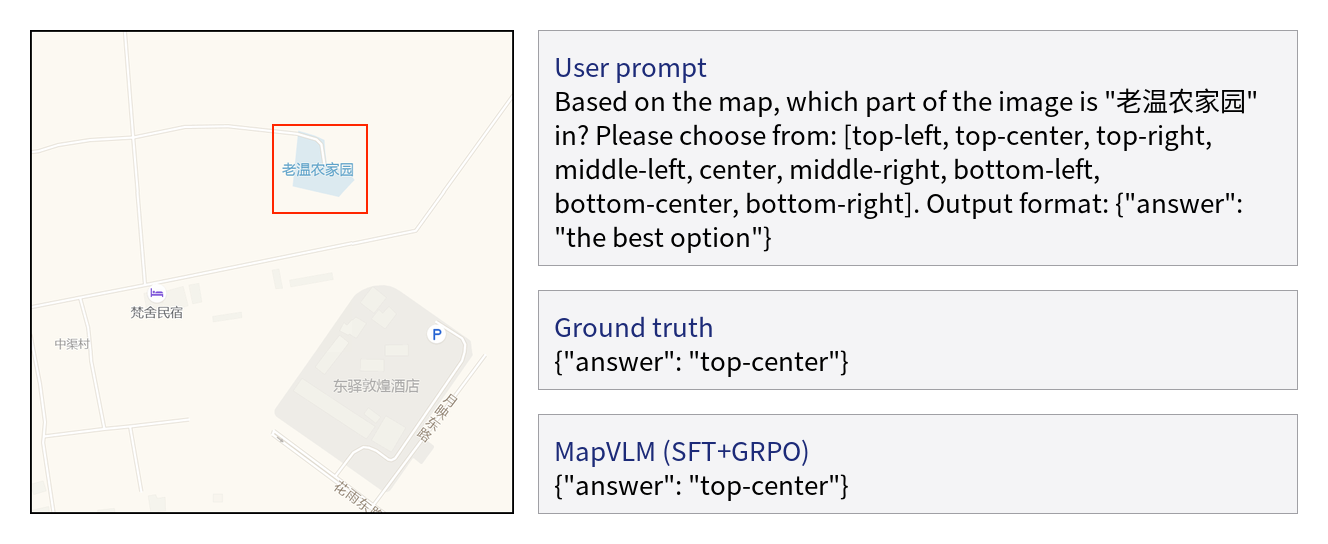}
\caption{AOI Location (T1).}
\label{fig:ex_t1}
\end{subfigure}
\\[6pt]
\begin{subfigure}[b]{0.62\textwidth}
\centering
\includegraphics[width=\textwidth]{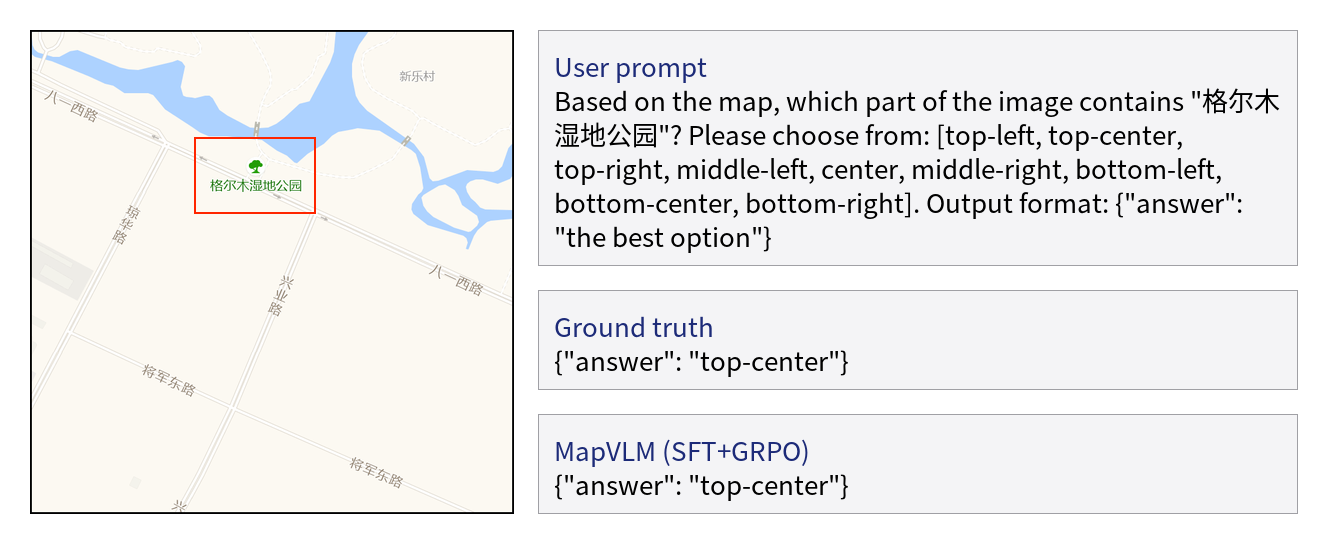}
\caption{POI Location (T2).}
\label{fig:ex_t2}
\end{subfigure}
\\[6pt]
\begin{subfigure}[b]{0.62\textwidth}
\centering
\includegraphics[width=\textwidth]{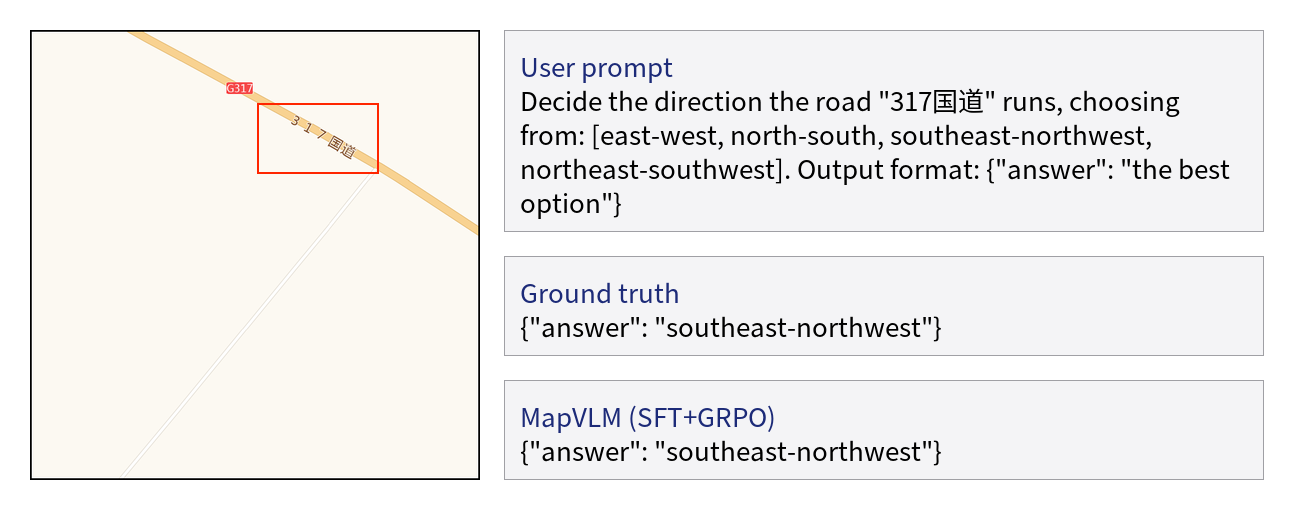}
\caption{Road Orientation (T3).}
\label{fig:ex_t3}
\end{subfigure}
\\[6pt]
\begin{subfigure}[b]{0.62\textwidth}
\centering
\includegraphics[width=\textwidth]{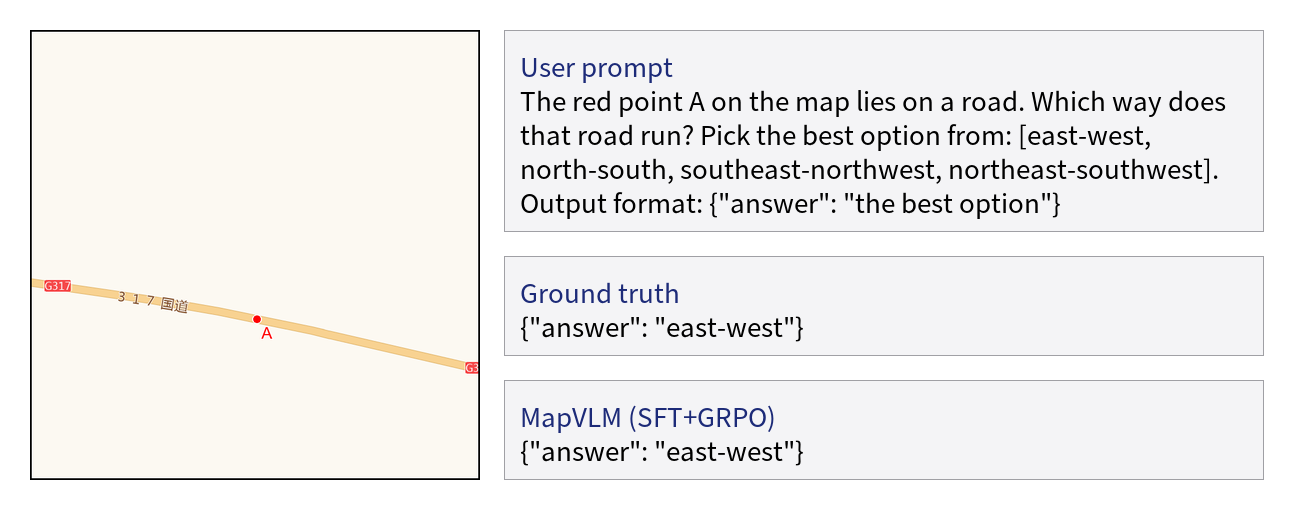}
\caption{Point-Guided Road Orientation (T4).}
\label{fig:ex_t4}
\end{subfigure}
\caption{Example cases for the coarse classification tasks of Level 1: (a) AOI Location, (b) POI Location, (c) Road Orientation, and (d) Point-Guided Road Orientation. In each map, the red box is a reading aid that highlights the queried entity's Chinese label and is not part of the model input.}
\label{fig:ex_l1}
\end{figure*}

\begin{figure*}[!tbp]
\centering
\begin{subfigure}[b]{0.75\textwidth}
\centering
\includegraphics[width=\textwidth]{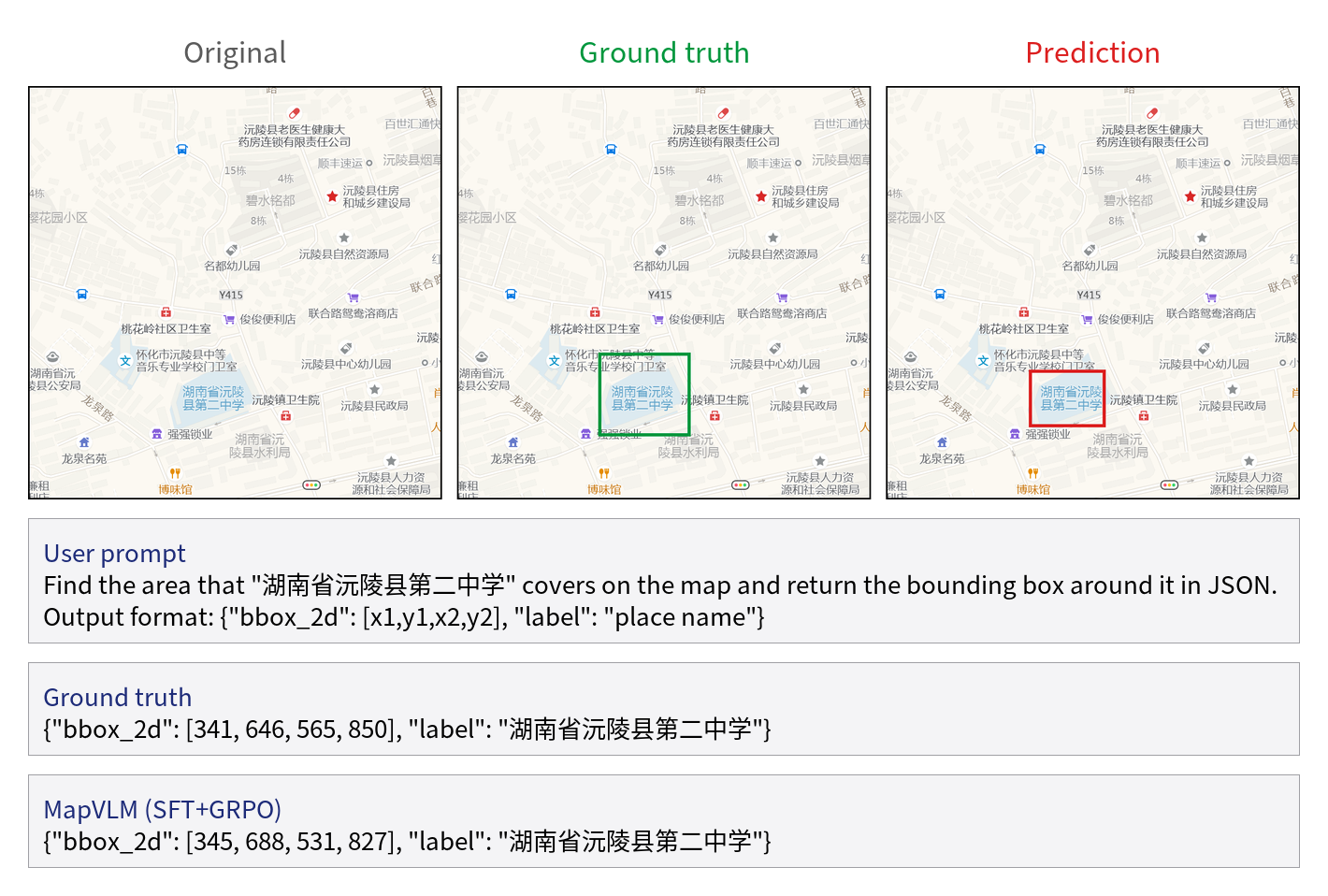}
\caption{AOI Grounding (T5).}
\label{fig:ex_t5}
\end{subfigure}
\\[8pt]
\begin{subfigure}[b]{0.75\textwidth}
\centering
\includegraphics[width=\textwidth]{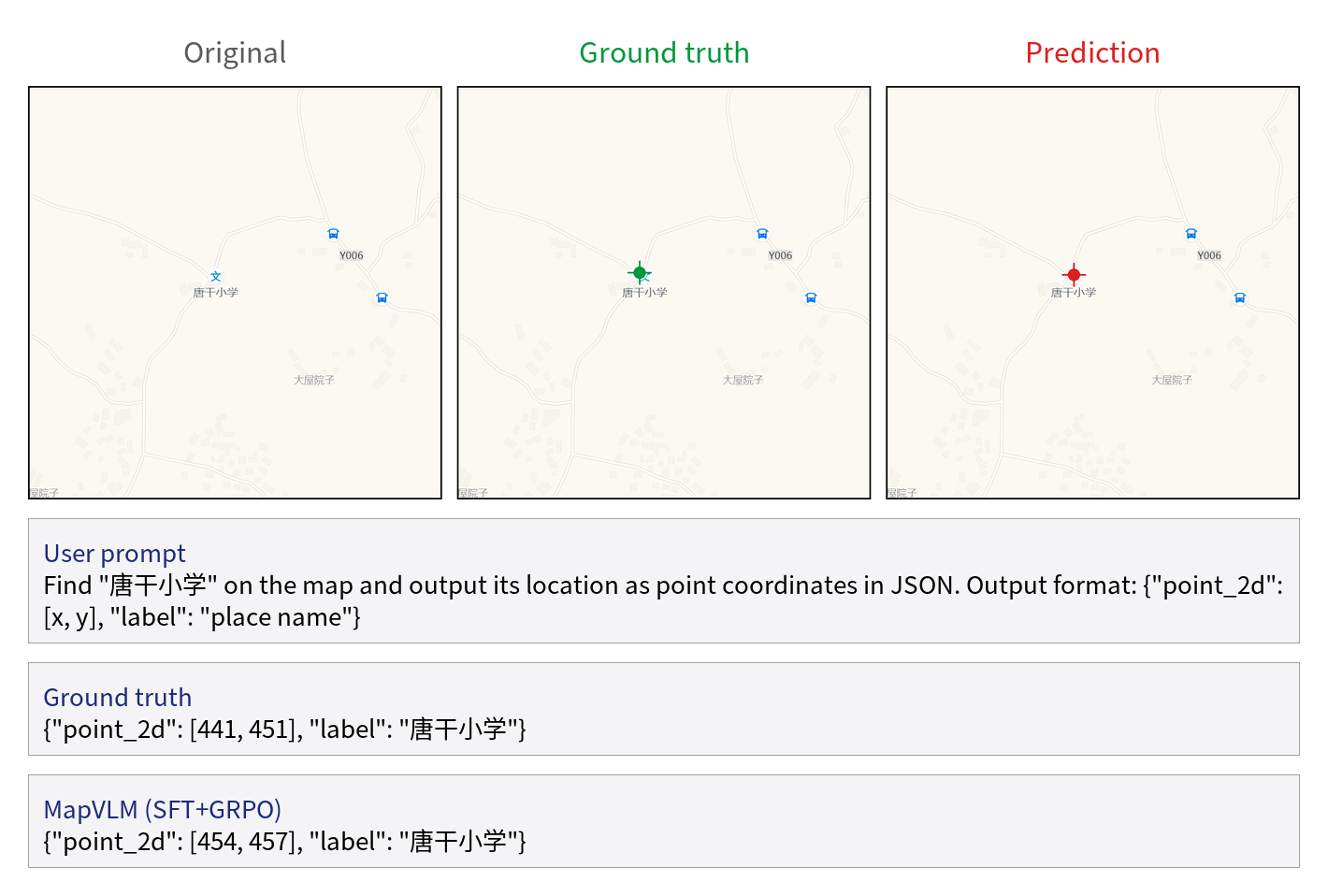}
\caption{POI Grounding (T6).}
\label{fig:ex_t6}
\end{subfigure}
\caption{Example cases for the fine-grained grounding tasks of Level 1: (a) AOI Grounding and (b) POI Grounding. In each case, from left to right, we show the original input map, the ground-truth box or point (green), and the MapVLM prediction (red). The ground-truth and predicted coordinates are normalized to the range $[0, 1000]$.}
\label{fig:ex_grounding}
\end{figure*}

\begin{figure*}[!tbp]
\centering
\begin{subfigure}[b]{0.9\textwidth}
\centering
\includegraphics[width=\textwidth]{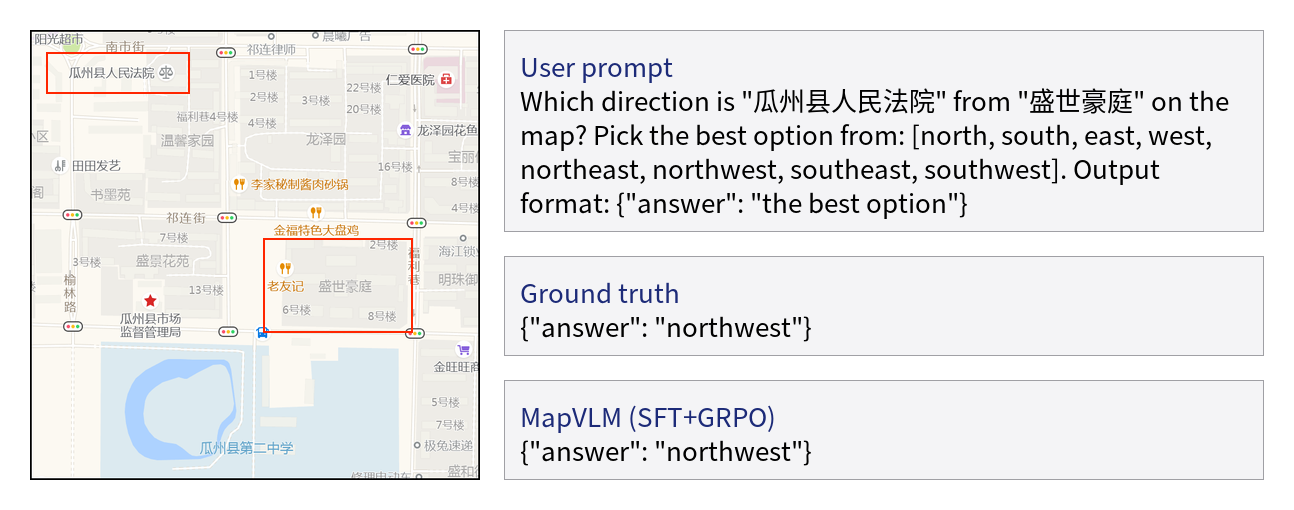}
\caption{AOI Relation (T7).}
\label{fig:ex_t7}
\end{subfigure}
\\[8pt]
\begin{subfigure}[b]{0.47\textwidth}
\centering
\includegraphics[width=\textwidth]{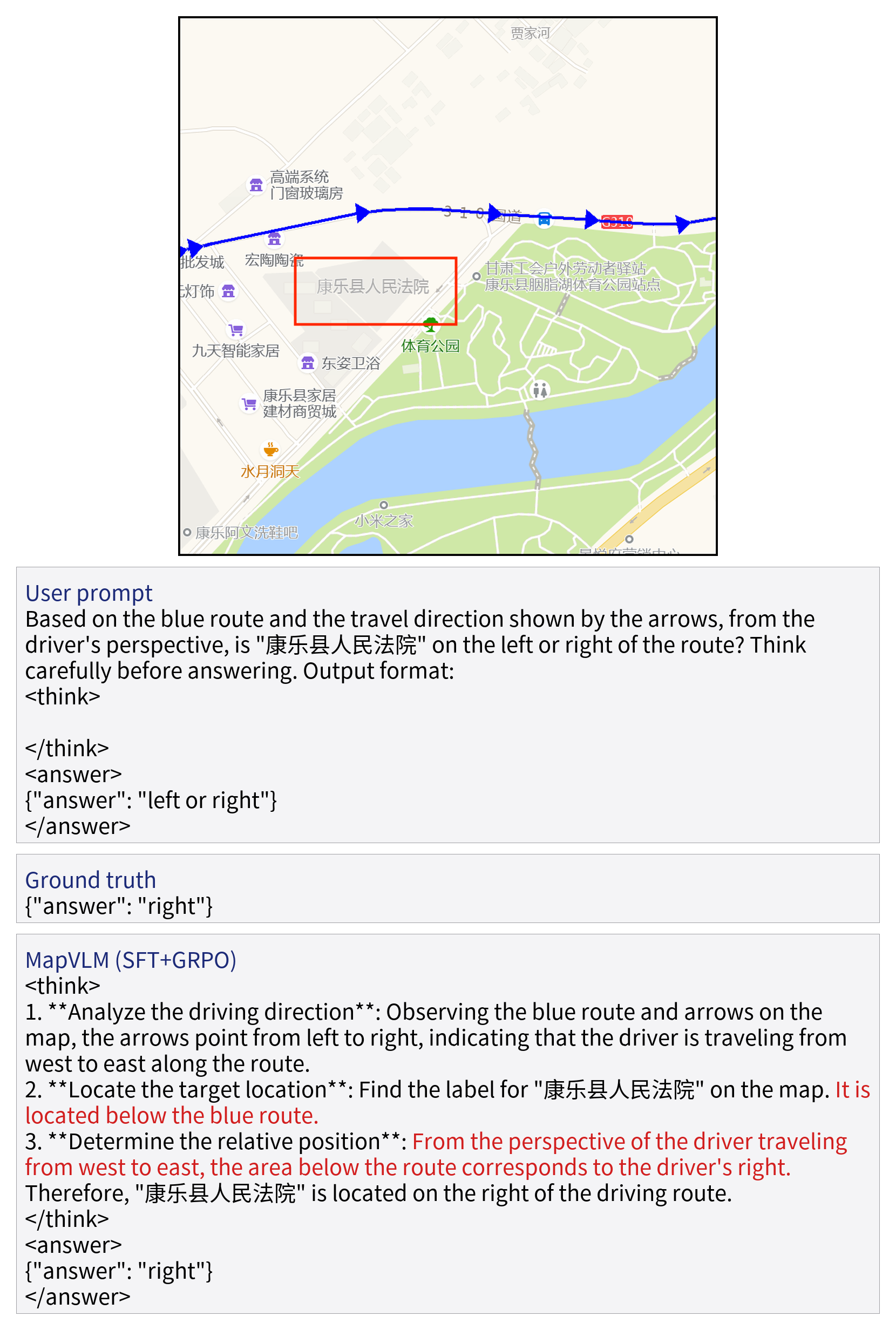}
\caption{AOI--Route Relation (T8).}
\label{fig:ex_t8}
\end{subfigure}
\hfill
\begin{subfigure}[b]{0.47\textwidth}
\centering
\includegraphics[width=\textwidth]{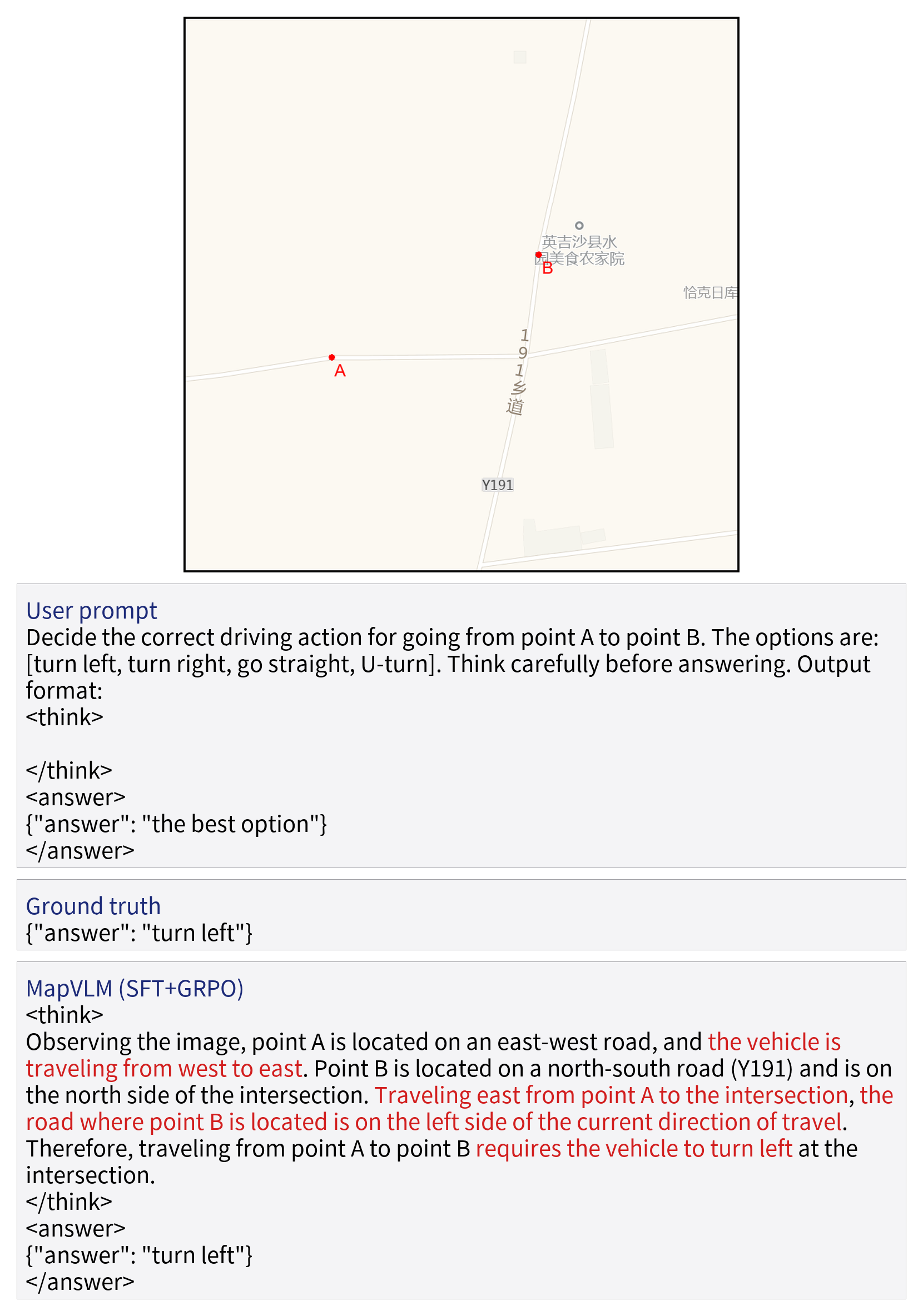}
\caption{Road Turn (T9).}
\label{fig:ex_t9}
\end{subfigure}
\caption{Example cases for the Level 2 tasks (relational understanding): (a) AOI Relation, (b) AOI--Route Relation, and (c) Road Turn. In (a) and (b), the red boxes are a reading aid that highlights the queried entities' Chinese labels and are not part of the model input.}
\label{fig:ex_l2}
\end{figure*}

\begin{figure*}[!tbp]
\centering
\includegraphics[width=0.85\textwidth]{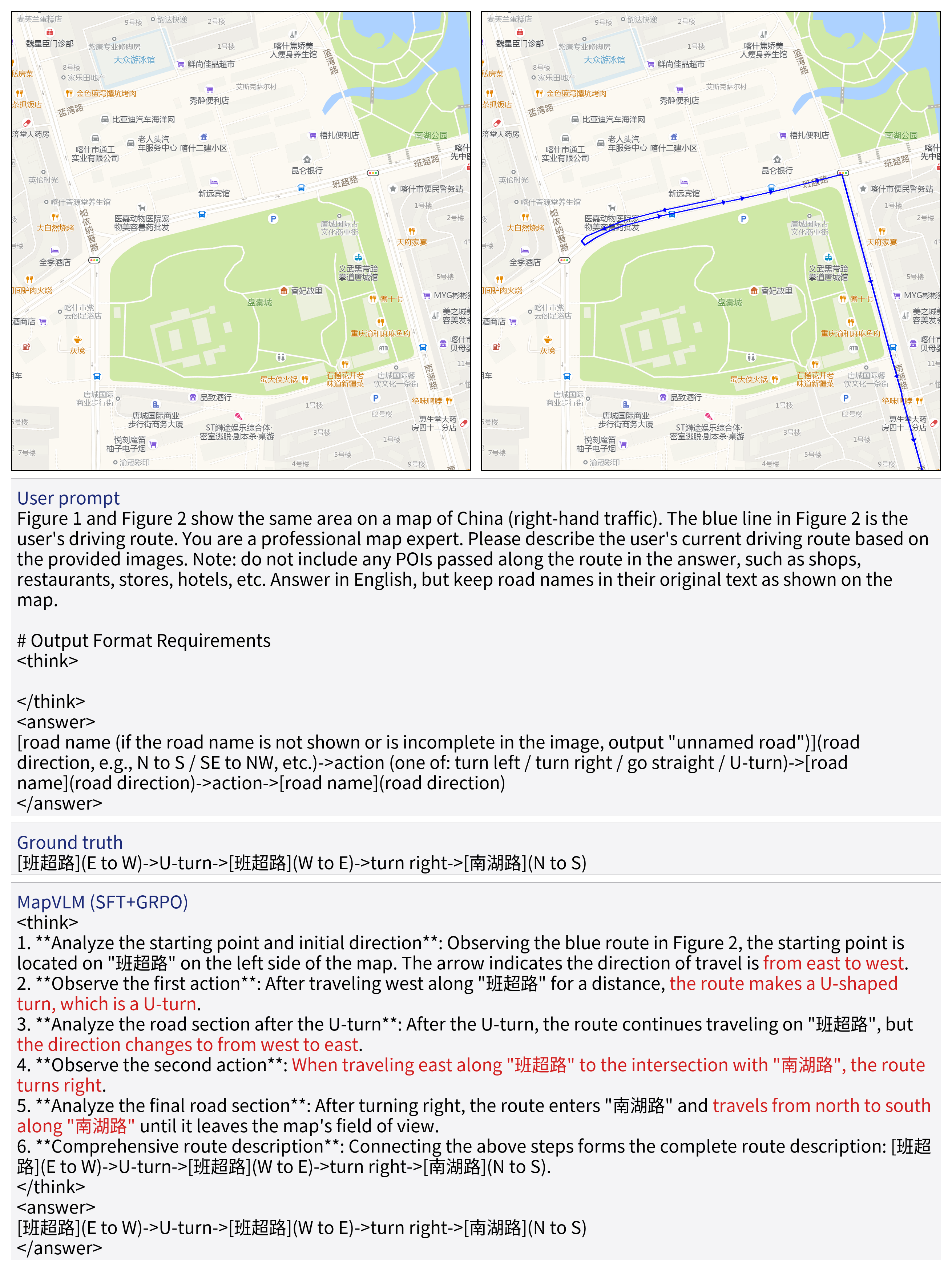}
\caption{Example case for Route Description (T10) of Level 3.}
\label{fig:ex_t10}
\end{figure*}

\begin{figure*}[!tbp]
\centering
\includegraphics[width=0.85\textwidth]{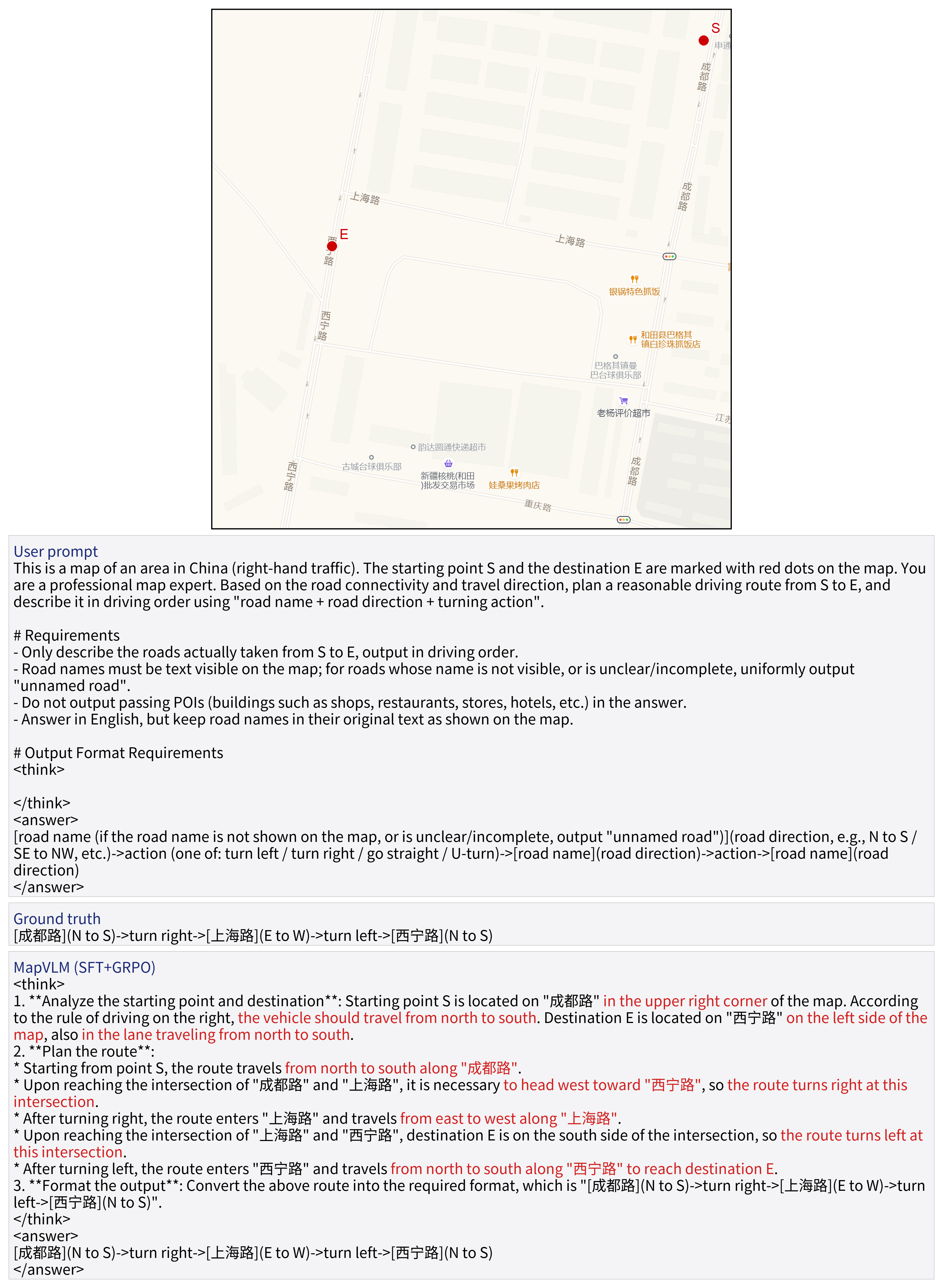}
\caption{Example case for Route Planning (T11) of Level 3.}
\label{fig:ex_t11}
\end{figure*}

This section shows an example for each task: the map image or images given to the model, the complete user prompt, the ground-truth answer, and the output of the unified MapVLM (SFT+GRPO). The cases are shown in Figures~\ref{fig:ex_l1}, \ref{fig:ex_grounding}, \ref{fig:ex_l2}, \ref{fig:ex_t10}, and~\ref{fig:ex_t11}. Chinese entity and road names are kept as they appear on the map. The key reasoning steps in the CoT outputs (T8--T11) are highlighted in red.

\end{document}